\documentclass[11pt]{article}

\usepackage[preprint]{acl}
\usepackage{times}
\usepackage{latexsym}
\usepackage[T1]{fontenc}
\usepackage[utf8]{inputenc}
\usepackage{microtype}
\usepackage{graphicx}
\usepackage{booktabs}
\usepackage{amsmath,amssymb}
\usepackage{multirow}
\usepackage{enumitem}
\usepackage{makecell}
\usepackage{array}
\usepackage{xurl}

\title{Video LLMs Can Read a Wall Clock but Cannot Run a Stopwatch:\\How Duration Priors Override Timestamp Grounding}

\author{
  Shaojun Zhou$^{1}$ \quad
  Pengyu Wang$^{1}$ \quad
  Chenkun Tan$^{1}$ \quad
  Qirui Zhou$^{1}$ \quad
  Yanxin Chen$^{1}$ \quad
  Xipeng Qiu$^{1,2}$\thanks{\hspace{0.3em}Corresponding author.} \\
  $^{1}$Fudan University \qquad $^{2}$Shanghai Innovation Institute \\
  \texttt{sjzhou26@m.fudan.edu.cn}
}

\begin{document}
\maketitle

\begin{abstract}
Video Large Language Models (Video LLMs) pair visual frames with symbolic timestamps or temporal embeddings to ground reasoning in physical time. Evaluating nine open-weight models (2B--27B across three families, including reinforcement-learned Time-R1-7B), we uncover a sharp dissociation: explicit-timestamp models read a \emph{wall clock} reliably, scaling total duration ($E_t{=}0.91\text{--}1.02$) and event midpoints ($E_t{=}0.79\text{--}0.97$) linearly with timestamps, but fail to run a \emph{stopwatch} for interval widths ($E_t{=}0.17\text{--}0.46$ across all six models tested once total-length cues are controlled). This failure persists at 27B scale, on reannotated boundaries, under genuine $2\times$ slow-motion, and with 8K-token thinking, yet disappears on pure-text timelines (interval-width $E_t{\ge}0.94$). Interventional probes (verb-prior regression, timestamp shuffling, and selective timestamp-token substitution) trace the gap to multimodal duration priors and non-localized length cues overriding event-span timestamps. We propose \textbf{Counterfactual Temporal Supervised Fine-Tuning (SFT)}, combining global and background-spliced speed counterfactuals with explicit boundary-arithmetic supervision. Across five Video LLMs at matched budgets, it raises fixed-length interval elasticity to $0.28\text{--}0.52$ (up to $2.15\times$ over $1\times$ matched controls and $1.62\times$--$1.63\times$ over dynamically spliced $1\times$ controls, $p{<}0.001$) and improves fixed-length grounding over $1\times$ matched controls across all five models without harming general benchmarks.
\end{abstract}

\section{Introduction}
\label{sec:intro}

\begin{figure*}[t]
  \centering
  \includegraphics[width=0.80\textwidth]{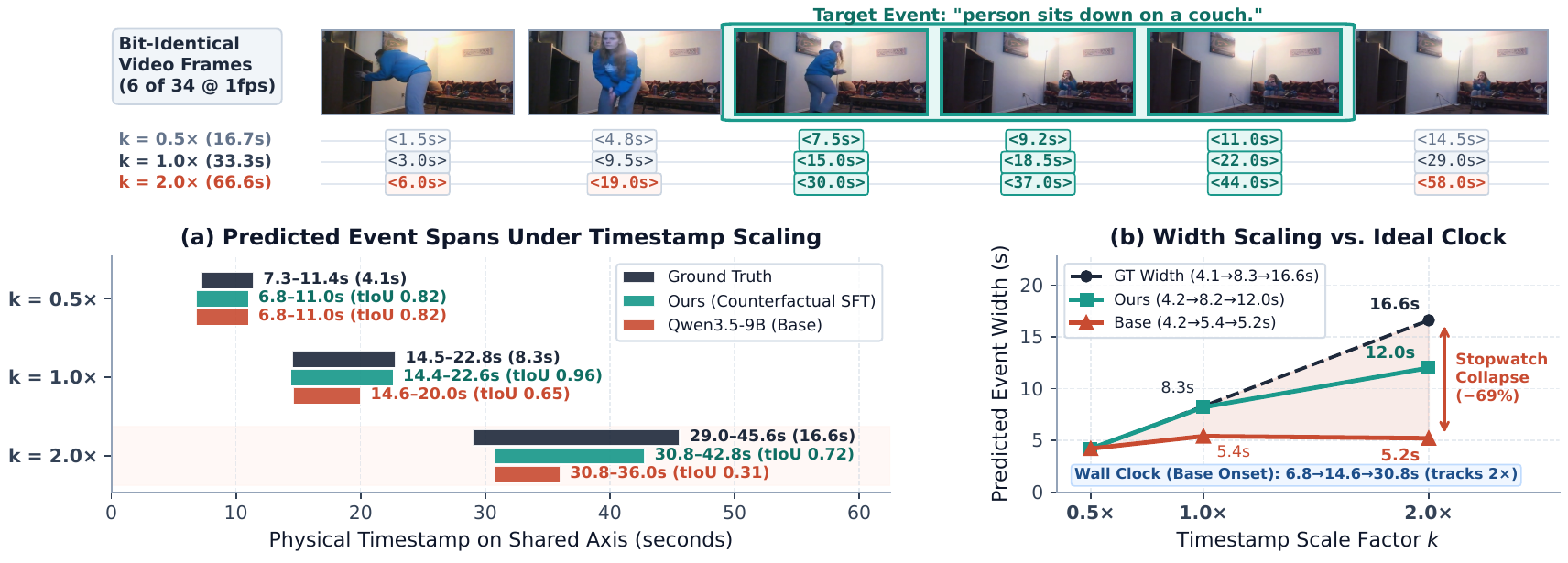}
  \caption{\textbf{Wall-Clock vs.\ Stopwatch dissociation} on Charades-STA (\texttt{Y665P.mp4}, \emph{``person sits down on a couch.''}, $33.3\text{s}$). \textbf{Top:} Bit-identical frames with $k{\in}\{0.5,1,2\}$ timestamps. \textbf{(a)--(b):} Qwen3.5-9B tracks onset ($6.8{\to}14.6{\to}30.8\text{s}$) but freezes width ($4.2{\to}5.4{\to}5.2\text{s}$ vs.\ $4.1/8.3/16.6\text{s}$, tIoU $0.31$ at $2\times$); Ours restores scaling ($4.2{\to}8.2{\to}12.0\text{s}$, tIoU $0.72\text{--}0.96$).}
  \label{fig:teaser}
\end{figure*}

Grounding natural language in video requires resolving both \emph{when} an event occurs and \emph{how long} it lasts. Modern Video LLMs encode physical time via explicit textual timestamps---such as \texttt{<12.0 seconds>} in Qwen3.5 and Qwen3-VL \citep{qwen2026qwen35,bai2025qwen3vl}, \texttt{12.0 seconds} in GLM-4.6V \citep{glm2025glm46v}, and \texttt{00:12} in Gemma~4 \citep{gemma2026gemma4}---or time-scaled rotary embeddings \citep{wang2024qwen2vl,bai2025qwen25vl}. Adaptive keyframe selectors \citep{tang2025aks,zhang2025qframe,zanella2026codecselect} likewise assume that explicit timestamps keep temporal grounding intact under non-uniform pruning.

Providing symbolic timestamps in context, however, does not ensure that models compute durations from them. In Figure~\ref{fig:teaser}, scaling a Charades-STA \citep{gao2017tall} clip's timestamps across $0.5\times$, $1.0\times$, and $2.0\times$ on identical frames shows that Qwen3.5-9B tracks the onset faithfully ($6.8\text{s} \to 14.6\text{s} \to 30.8\text{s}$ vs.\ $29.0\text{s}$ at $2.0\times$), but predicts $30.8\text{--}36.0\text{s}$ instead of $29.0\text{--}45.6\text{s}$. Its span width stays frozen at $5.2\text{s}$ ($4.2{\to}5.4{\to}5.2\text{s}$), dropping temporal IoU (tIoU) from $0.65$ to $0.31$. \textbf{Current Video LLMs can read a wall clock, but struggle to run a stopwatch.}

We frame this dissociation as a multimodal instance of parametric and visual priors overriding symbolic context \citep{longpre2021entity,zhou2023contextfaithful}: Video LLMs encode strong commonsense and visual-kinematic duration priors \citep{zhou2019mctaco,benaim2020speednet}, while implicit numeral subtraction across dense visual tokens is fragile \citep{wallace2019numeracy,stolfo2023arithmetic}. Unlike pre-LLM location biases \citep{otani2020uncovering,yuan2021closer}, modern Video LLMs copy single timestamps reliably but fall back on duration priors and global scale cues when measuring spans.

Our contributions are threefold:
\begin{itemize}[leftmargin=1.2em,itemsep=0.2pt,topsep=0.6pt]
  \item \textbf{Cross-family diagnosis (\S\ref{sec:phenomenon}):} Formalizing \emph{Time} ($E_t$) and \emph{Frame Elasticity} ($E_f$) across nine Video LLMs (three families, including RLVR-trained Time-R1-7B), CharadesTimeLens, and ActivityNet, we show width under-scaling persists across scale, slow-motion, and 8K thinking.
  \item \textbf{Interventional probes (\S\ref{sec:mechanism}):} Text timelines, verb-prior regression, shuffling, and timestamp-token substitution isolate duration priors and global scale cues.
  \item \textbf{Counterfactual Temporal SFT (\S\ref{sec:method}--\S\ref{sec:experiments}):} Global and spliced speed counterfactuals with boundary arithmetic improve fixed-length grounding across five models (plus frame-matched and keyframe tests on 9B) without harming general benchmarks.
\end{itemize}

\section{Related Work}
\label{sec:related}

\paragraph{Parametric Priors, Numeracy, and Context Faithfulness.}
LLMs often favor parametric memory \citep{longpre2021entity,zhou2023contextfaithful} and commonsense durations \citep{zhou2019mctaco} over conflicting context, while implicit numeral arithmetic remains fragile \citep{wallace2019numeracy,stolfo2023arithmetic}. Prior shortcuts and language-prior conflicts in MLLMs \citep{goyal2017making,leng2024vcd,tan2025decoupled} and pre-LLM localization \citep{otani2020uncovering} motivated out-of-distribution (OOD) splits \citep{yuan2021closer}, unified or reannotated multimodal corpora \citep{wang2025unifiedvisual,zhang2026timelens}, and counterfactual augmentation \citep{kaushik2020counterfactual}. We identify an asymmetric Video LLM failure: accurate instant reading paired with prior-anchored widths.

\paragraph{Temporal Interfaces, Post-Training, and Diagnostics.}
Video LLMs encode time via text timestamps \citep{ren2024timechat,chen2024timemarker,bai2025qwen3vl,qwen2026qwen35,qwen2026qwen38,glm2025glm46v,gemma2026gemma4}, time tokens \citep{huang2024lita,guo2025vtgllm,deng2024seq2time}, time-scaled multimodal RoPE (MRoPE; \citealp{wang2024qwen2vl,bai2025qwen25vl}), cross-attention or unified multimodal architectures \citep{wang2026mossvideopreview,wang2026mossvl}, visual overlays \citep{wu2025numpro}, or prompt prefixes \citep{li2024llavaov}; \citet{jin2026outputtime} study output formats. Recent reinforcement learning with verifiable rewards (RLVR) methods optimize tIoU via GRPO \citep{shao2024deepseekmath,wang2025timer1,li2025videochatr1}, endpoint asymmetry \citep{zou2026finishstrong}, or counterfactual sensitivity \citep{du2026crpo}. Adaptive selectors \citep{tang2025aks,zhang2025qframe,zanella2026codecselect,fan2026groundvts} prune frames assuming timestamps suffice, while diagnostics probe perception \citep{liu2024tempcompass}, speed \citep{benaim2020speednet,wu2026seeingfast}, consistency \citep{jung2025consistency}, compositionality \citep{li2026timeblind}, motion \citep{bhatia2026motionblind}, attention \citep{shin2026beforeitfades,du2026knowwhen}, and prior conflict \citep{sethuraman2026reveal}. We isolate stopwatch failure via timestamp scaling and fix it via counterfactual SFT.

\section{Diagnosing Stopwatch Failure}
\label{sec:phenomenon}

\begin{figure*}[t]
  \centering
  \includegraphics[width=0.82\textwidth]{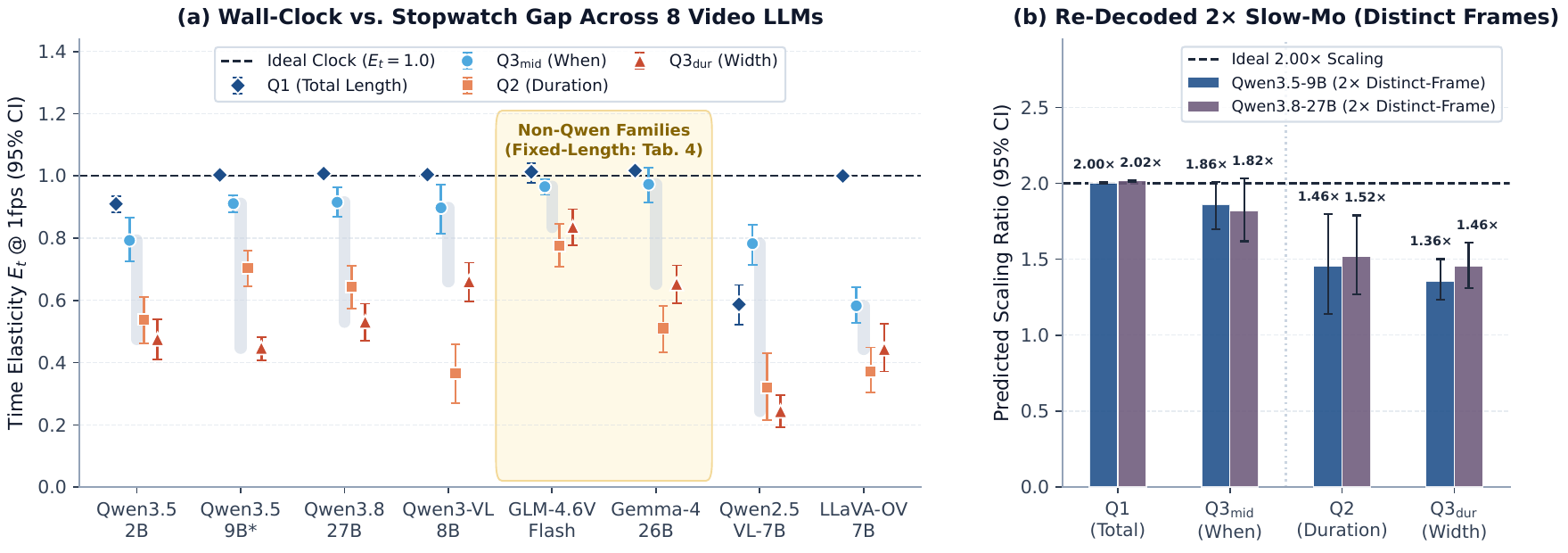}
  \caption{\textbf{Wall-Clock vs.\ Stopwatch dissociation across three LLM families.} \textbf{(a)} Mean time elasticity $E_t$ ($1$\,fps) across eight general Video LLMs ($^*n{=}500$ on 9B, $n{=}200$ others; 95\% CIs; Time-R1-7B in Table~\ref{tab:phenomenon}; grey bars highlight the Q3$_{\text{mid}}{\to}$Q3$_{\text{dur}}$ drop). Explicit-timestamp models track Q1 and Q3$_{\text{mid}}$ near $1.0$ but under-scale Q2 and Q3$_{\text{dur}}$. \textbf{(b)} Re-decoded $2\times$ slow-motion with distinct frames ($n{=}50, 1$\,fps) reproduces duration under-scaling ($1.36\times$--$1.52\times$ vs.\ $2.00\times$--$2.02\times$ Q1 and $1.82\times$--$1.86\times$ Q3$_{\text{mid}}$).}
  \label{fig:dissociation}
\end{figure*}

\begin{table*}[t]
\centering
\footnotesize
\renewcommand{\arraystretch}{0.88}
\setlength{\tabcolsep}{1.2pt}
\begin{tabular}{lllcccccc}
\toprule
Model & Backbone & Interface & $n$ & Q1 $E_t$ & Q3$_{\text{mid}}$ $E_t$ & \makecell{Q2 $E_t$\\(1/2fps)} & \makecell{Q3$_{\text{dur}}$ $E_t$\\(1/2fps)} & \makecell{$E_f$\\(Q2/Q3$_{\text{dur}}$)} \\
\midrule
Qwen3.5-2B & Qwen3.5 & Explicit $\langle t\,\text{s}\rangle$ & 200 & 0.91 & 0.79 & 0.54 / 0.46 & 0.48 / 0.54 & +0.24 / $-$0.13 \\
Qwen3.5-9B & Qwen3.5 & Explicit $\langle t\,\text{s}\rangle$ & 500 & 1.00 & 0.91 & 0.70 / 0.39 & 0.45 / 0.44 & +0.06 / $-$0.03 \\
Qwen3.8-27B & Qwen3.5$^\star$ & Explicit $\langle t\,\text{s}\rangle$ & 200 & 1.01 & 0.92 & 0.64 / 0.65 & 0.53 / 0.58 & +0.03 / $-$0.02 \\
Qwen3-VL-8B & Qwen3 & Explicit $\langle t\,\text{s}\rangle$ & 200 & 1.00 & 0.90 & 0.37 / 0.52 & 0.66 / 0.76 & $-$0.05 / $-$0.23 \\
Qwen2.5-VL-7B & Qwen2.5 & Implicit MRoPE & 200 & 0.59 & 0.78 & 0.32 / 0.89$^\S$ & 0.24 / 0.38 & +0.48 / +0.06 \\
Time-R1-7B (RLVR) & Qwen2.5 & Implicit MRoPE & 200 & 0.74 & 0.81 & 0.76 / 1.10 & 0.36 / 0.39 & +0.08 / +0.01 \\
LLaVA-OV-7B & Qwen2 & Prompt prefix & 200 & 1.00 & 0.58 & 0.37 / 0.19 & 0.44 / 0.31 & +0.13 / $-$0.19 \\
GLM-4.6V-Flash & GLM-4 & Explicit $t\,\text{s}$ & 200 & 1.01 & 0.97 & 0.78 / 0.63 & 0.84$^\dagger$ / 0.77$^\dagger$ & $-$0.15 / $-$0.21 \\
Gemma-4-26B-A4B$^\ddagger$ & Gemma-4 & Explicit \texttt{mm:ss} & 200 & 1.02 & 0.97 & 0.51 / 0.51 & 0.65$^\dagger$ / 0.61$^\dagger$ & +0.22 / $-$0.07 \\
\midrule
\multicolumn{3}{l}{Qwen3.5-9B on Clean-Boundary CharadesTimeLens ($1$/$2$\,fps)} & 500 & 1.00 & 0.94 & 0.82 / 0.47 & 0.50 / 0.52 & $-$0.15 / $-$0.12 \\
\multicolumn{3}{l}{Qwen3.5-9B on ActivityNet ($0.5$/$1$\,fps; $36\text{--}237\text{s}$)} & 100 & 0.97$^*$ & 0.69 & 0.46 / 0.49 & 0.51 / 0.55 & $-$0.03 / $-$0.11 \\
\bottomrule
\end{tabular}
\caption{Mean Wall-Clock vs.\ Stopwatch elasticity across nine Video LLMs on Charades-STA ($1$/$2$\,fps), CharadesTimeLens \citep{zhang2026timelens}, and ActivityNet ($0.5$/$1$\,fps; ideal: $E_t{=}1, E_f{=}0$; Q1 and Q3$_{\text{mid}}$ at $1$\,fps, $0.5$\,fps on ActivityNet). $^\star$Qwen3.5 architecture. $^\dagger$Total-length cues ($\hat{w}\propto\hat{T}$): in fixed-length streams (Table~\ref{tab:ood}), GLM-4.6V and Gemma-4 drop to Q3$_{\text{dur}}$ $E_t{=}0.458 / 0.385$ ($22.5\%$ R@0.5). $^\ddagger$All decoded frames passed; integer \texttt{mm:ss} rounds sub-second $k{=}0.5$ stamps. $^\S$$k{=}0.5$ collapse ($2.0\text{s}$ vs.\ $10.2\text{s}$ at $k{\in}\{1,2\}$). $^*$ActivityNet $0.5$\,fps Q1 median ($0.97$; mean $0.14$ from occasional minute-unit outputs). Skip audits in Appendix~\ref{app:diag_tables}.}
\label{tab:phenomenon}
\end{table*}

\subsection{Time and Frame Elasticity}
\label{sec:elasticity_def}

To separate symbolic timestamp grounding from frame counting and parametric priors, we independently vary two factors per clip $i$: the \emph{timestamp scale} $k \in \{0.5, 1.0, 2.0\}$ and the \emph{sampling rate} $f \in \{f_{\text{low}}, f_{\text{high}}\}$. At fixed $f$, visual frames are decoded once so visual tokens are bit-identical across $k$, while every frame timestamp $t_m$ and total duration $T$ scale to $k t_m$ and $k T$. Varying $f$ at fixed $k{=}1.0$ doubles visual tokens while holding physical timestamps fixed.

Under greedy decoding, we issue three queries per clip: \textbf{Q1} (total length $\hat{T}$), \textbf{Q2} (event duration $\hat{d}$), and \textbf{Q3} (interval $[\hat{t}_s, \hat{t}_e]$, decomposed into midpoint $\hat{t}_{\text{mid}} = \frac{1}{2}(\hat{t}_s + \hat{t}_e)$ and width $\hat{w} = \hat{t}_e - \hat{t}_s$). All localization metrics (mean tIoU, mIoU; Recall at $\text{tIoU}{\ge}0.5$, R@0.5) use \textbf{strict full-$n$ scoring} (unparseable outputs score $0.0$). Over positive predictions $\hat{y}_i(f, k) > 10^{-6}$, we define per-sample \textbf{Time Elasticity} $E_t$ and \textbf{Frame Elasticity} $E_f$ as log-log OLS slopes and report means (95\% bootstrap CIs):
\begin{align}
  E_t^{(i)}(f) &= \frac{\mathrm{Cov}_k(\log k,\, \log \hat{y}_i(f, k))}{\mathrm{Var}_k(\log k)}, \nonumber\\
  E_f^{(i)}(k) &= \frac{\mathrm{Cov}_f(\log f,\, \log \hat{y}_i(f, k))}{\mathrm{Var}_f(\log f)}.
  \label{eq:elasticity}
\end{align}
On symmetric $k \in \{0.5, 1, 2\}$, Eq.~\eqref{eq:elasticity} simplifies to $E_t^{(i)} = \frac{1}{2}\log_2(\hat{y}_i(2)/\hat{y}_i(0.5))$, measuring sensitivity across the $4\times$ endpoint span; we pair it with per-speed mean absolute error (MAE), R@0.5, and piecewise slopes $E_t^{(0.5\to 1)}, E_t^{(1\to 2)}$ (Table~\ref{tab:piecewise}; Appendix~\ref{app:diag_tables} verifies $0.1\text{s}$ zero-imputation shifts Q3$_{\text{dur}}$ by $\le 0.03$ and Q2 by $\le 0.06$). An ideal clock gives $E_t{=}1, E_f{=}0$; a frame counter gives $E_t{=}0, E_f{=}1$; a fixed prior gives $E_t{\approx}0, E_f{\approx}0$.

\subsection{Wall-Clock vs.\ Stopwatch Dissociation}
\label{sec:phenom_results}

We evaluate nine Video LLMs (2B--27B) across three families on Charades-STA ($f \in \{1.0, 2.0\}$\,fps, $n{\ge}200$): explicit-timestamp Qwen3.5-2B/9B \citep{qwen2026qwen35}, Qwen3.8-27B \citep{qwen2026qwen38}, and Qwen3-VL-8B \citep{bai2025qwen3vl}; implicit-MRoPE Qwen2.5-VL-7B \citep{bai2025qwen25vl} and its GRPO temporal specialist Time-R1-7B \citep{wang2025timer1}; prefix-prompted LLaVA-OneVision-7B \citep{li2024llavaov}; GLM-4.6V-Flash \citep{glm2025glm46v}; and Gemma-4-26B-A4B-it \citep{gemma2026gemma4}, alongside CharadesTimeLens ($n{=}500$; \citealp{zhang2026timelens}) and ActivityNet ($n{=}100, 36\text{--}237\text{s}$; \citealp{krishna2017dense}).

\paragraph{Reading instants vs.\ measuring spans.}
Across Table~\ref{tab:phenomenon} and Figure~\ref{fig:dissociation}a, explicit-timestamp models track wall-clock instants reliably (Q1 $E_t{=}0.91\text{--}1.02$; Q3$_{\text{mid}}{=}0.79\text{--}0.97$) with negligible frame leakage on 9B and 27B ($|E_f|{\le}0.06$, and ${\le}0.071$ up to $2$\,fps in Table~\ref{tab:widefps}), whereas implicit-MRoPE Qwen2.5-VL remains sensitive to frame count on Q2 ($E_f{=}+0.48$). Interval-width elasticity Q3$_{\text{dur}}$, however, drops sharply: Qwen3.5-9B reaches only $0.45$ at $1$\,fps---cutting $k{=}2$ R@0.5 from $64.8\%$ to $42.2\%$---and scaling to 27B ($0.53$) leaves the gap intact. Unlike scalar Q2, which is asymmetric on MRoPE models (Table~\ref{tab:piecewise}), Q3$_{\text{dur}}$ behaves symmetrically across both halves, making it our cleanest diagnostic.

\paragraph{Persistence across RLVR, interfaces, and datasets.}
RLVR post-training does not resolve this split. Time-R1-7B improves normal-speed grounding and instant tracking over Qwen2.5-VL, but its Q3$_{\text{dur}}$ elasticity remains low ($0.36$ trimmed, $0.22$ fixed-length; Table~\ref{tab:ood}), even under its official \texttt{<think>...\allowbreak</think><answer>} template ($0.42$ trimmed, $0.21$ fixed-length). On trimmed clips, GLM-4.6V and Gemma-4 show higher apparent elasticity despite weak grounding, then collapse to $0.458$ and $0.385$ once total duration is fixed, revealing total-length cues ($\hat{w}\propto\hat{T}$). CharadesTimeLens and ActivityNet replicate the dissociation (Table~\ref{tab:phenomenon}).

\paragraph{Controls for noise, frame repetition, visibility, and thinking.}
Simulating an unbiased clock with independent boundary noise matching Base 9B's midpoint spread ($2.89 / 5.81 / 12.25\text{s}$) predicts Q3$_{\text{dur}}$ $E_t{=}1.006$ rather than the observed $0.447$, ruling out measurement attenuation. Re-decoding clips rendered at $2\times$ slow-motion with distinct frames ($n{=}50$; Figure~\ref{fig:dissociation}b, Table~\ref{tab:real_slowmo}) reproduces the same under-scaling: 9B and 27B stretch Q2 and Q3$_{\text{dur}}$ by only $1.36\times$--$1.52\times$, versus $2.00\times$--$2.02\times$ for total length. Burning OCR timestamps onto every frame (Table~\ref{tab:overlay}) or enabling 8K-token thinking (Table~\ref{tab:ablation_500}) likewise leaves Q3$_{\text{dur}}$ at or below $0.52$.

\subsection{Probing Priors and Non-Localized Scale Cues}
\label{sec:mechanism}

\begin{figure*}[t]
  \centering
  \includegraphics[width=0.82\textwidth]{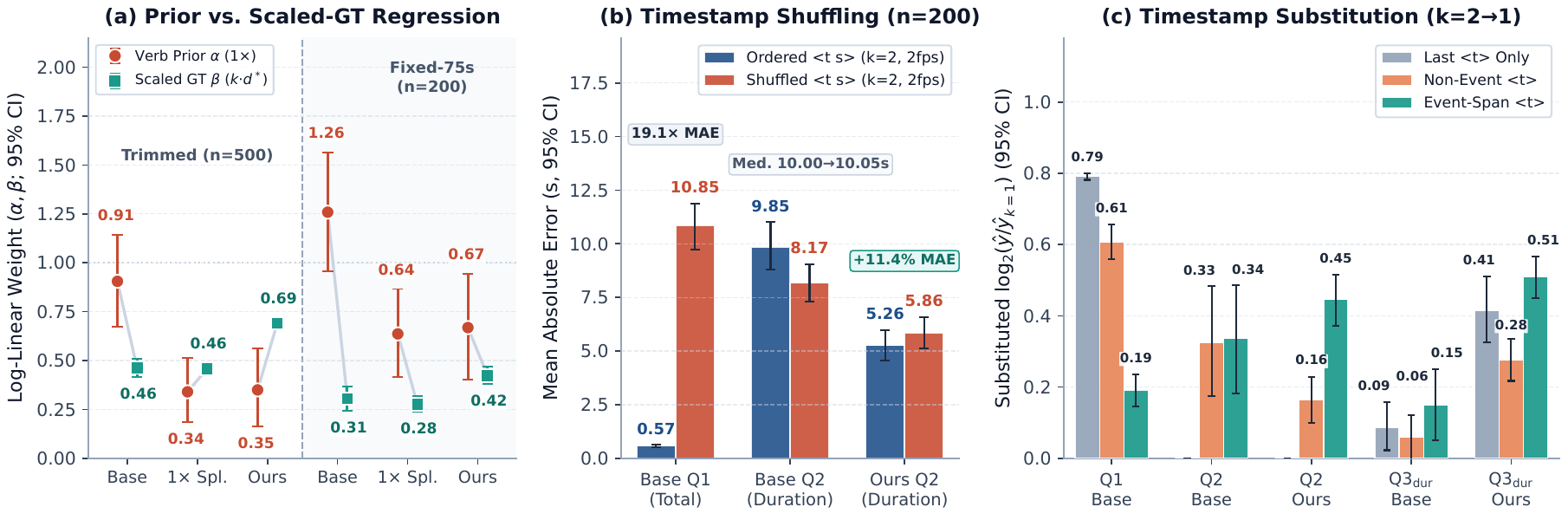}
  \caption{\textbf{Interventional probes on Qwen3.5-9B} (95\% CIs). \textbf{(a)} Regression $\log \hat{w}_{i,k} = c_0 + \alpha\log\mathrm{prior}_i + \beta\log(kd^*_i)$ against corpus verb priors ($n{=}500$ trimmed, $n{=}200$ fixed-length): $1\times$ Spliced lowers $\alpha$ ($0.34/0.64$) without lifting $\beta$ ($0.46/0.28$), whereas Ours lifts $\beta$ ($0.69/0.42$). \textbf{(b)} Shuffling ($k{=}2, 2$\,fps, $n{=}200$): Base Q2 median stays flat ($10.00{\to}10.05\text{s}$; MAE dips slightly as upper-tail errors contract), while Ours degrades $+11.4\%$. \textbf{(c)} Substitution ($k{=}2{\to}1, n{=}200$): Q1 tracks \texttt{Last <t>} ($0.79$); Ours localizes Q2 onto event spans ($2.71\times$ vs.\ Non-Event) and lifts Q3$_{\text{dur}}$ event scaling $3.4\times$ ($0.15{\to}0.51$) alongside a $0.41$ \texttt{Last <t>} anchor.}
  \label{fig:mechanism}
\end{figure*}

\begin{table}[t]
\centering
\scriptsize
\renewcommand{\arraystretch}{0.82}
\setlength{\tabcolsep}{1.6pt}
\begin{tabular}{llcccc}
\toprule
Model & Target & \makecell{Last $\langle t\rangle$\\(\% all)} & \makecell{Non-Ev.\\(\% all)} & \makecell{Event $\langle t\rangle$\\(\% all)} & \makecell{All $\langle t\rangle$\\($k{=}2$)} \\
\midrule
Base 9B & Q1 & \textbf{0.79} (100) & 0.61 (76) & 0.19 (24) & 0.79 \\
Base 9B & Q2 & 0.00 (0) & 0.33 (81) & 0.34 (84) & 0.40 \\
Base 9B & Q3$_{\text{dur}}$ & 0.09 (27) & 0.06 (19) & 0.15 (48) & 0.31 \\
\midrule
$1\times$ Spliced & Q2 & 0.00 (0) & 0.05 (14) & 0.22 (62) & 0.35 \\
$1\times$ Spliced & Q3$_{\text{dur}}$ & 0.15 (29) & 0.10 (20) & 0.30 (58) & 0.51 \\
\midrule
Ours (50/50) & Q2 & 0.00 (0) & 0.16 (26) & \textbf{0.45} (69) & 0.64 \\
Ours (50/50) & Q3$_{\text{dur}}$ & 0.41 (58) & 0.28 (38) & \textbf{0.51} (71) & 0.72 \\
Ours (100\% Spl.) & Q2 & 0.00 (0) & 0.20 (30) & 0.44 (66) & 0.66 \\
Ours (100\% Spl.) & Q3$_{\text{dur}}$ & 0.32 (46) & 0.26 (37) & 0.44 (63) & 0.69 \\
\bottomrule
\end{tabular}
\caption{\textbf{Selective timestamp-token substitution} ($k{=}2{\to}1$, $n{=}200, 1$\,fps, $+10\text{s}$ two-digit alignment offset; ideal \texttt{All} $\approx 0.79$ for Q1 (due to the $+10\text{s}$ offset) under \texttt{Last <t>} reading, $1.00$ for Q2/Q3$_{\text{dur}}$; includes $50/50$ mix and $100\%$ spliced ablation from \S\ref{sec:method}--\S\ref{sec:ablations}). Cells show $\bar{\Delta}_{\text{sub}}{=}\mathrm{mean}\,\log_2(\hat{y}_{\text{sub}}/\hat{y}_{k=1})$ and ratio-of-means share (\%) (fine-tuned Q1 is $0.78$ [98--99\%] on \texttt{Last <t>}).}
\label{tab:actpatch}
\end{table}

Converging probes trace stopwatch failure to multimodal \textbf{Duration-Prior Dominance} and global scale cues (Figure~\ref{fig:mechanism}, Table~\ref{tab:actpatch}; both also preview our Counterfactual SFT model from \S\ref{sec:method}).

\paragraph{Text-only controls and within-clip prior regression.}
Pure-text \texttt{<t seconds>} timelines on Base 9B ($n{=}200$, zero video; Appendix~\ref{app:impl}) rule out symbolic arithmetic failure: neutral \texttt{Event A} labels yield near-ideal scaling ($E_t{=}0.954$ on Q3$_{\text{dur}}$, $0.906$ on Q2, $100\%$ R@0.5), and real Charades captions still keep Q3$_{\text{dur}}$ at $0.943$. The collapse to $0.447$ is therefore specifically \emph{multimodal}, arising when dense visual tokens and visual boundary ambiguity let duration priors override timestamps. Regressing $\log \hat{w}_{i,k} = c_0 + \alpha \log \mathrm{prior}_i + \beta \log(k d_i^*)$ against Charades training verb medians ($93$ verbs; Figure~\ref{fig:mechanism}a), Base 9B weights the $1\times$ prior well above scaled ground truth ($\alpha{=}0.91$ vs.\ $\beta{=}0.46$; $60\%$ of $k{=}2$ predictions closer to the prior in log space). While $1\times$ Spliced lowers $\alpha$ without lifting $\beta$, Counterfactual SFT raises $\beta$ to $0.69$ on trimmed clips and $0.42$ on fixed-length streams, mirroring the separate $\log k$ slope $\beta_k$ (up from $0.50/0.29$ for $1\times$ Spliced to $0.78/0.47$). It also cuts trimmed predictions closer to the verb prior from $41.8\%$ to $16.8\%$, though fixed-length $\alpha > \beta$ shows prior removal remains partial.

\paragraph{Selective timestamp-token substitution and shuffling.}
Using a $+10\text{s}$ two-digit alignment offset, we substitute layer-0 timestamp embeddings from $k{=}2$ into $k{=}1$ across \textbf{Last $\langle t\rangle$}, \textbf{Event-Span $\langle t\rangle$} ($[t_s{-}1.5, t_e{+}1.5]\text{s}$), and \textbf{Non-Event $\langle t\rangle$} (Table~\ref{tab:actpatch}, Figure~\ref{fig:mechanism}b--c; note that partial substitution creates non-monotonic input stamps). Replacing \texttt{Last <t>} explains $100\%$ of Q1's shift, matching its $19.1\times$ shuffling error jump. For Base Q2, non-event and event-span substitutions yield nearly equal shifts ($0.33$ vs.\ $0.34$), and shuffling leaves the median flat ($10.00$ to $10.05\text{s}$; MAE dips only because high-end errors contract). Whereas $1\times$ Spliced curbs non-event leakage without restoring event scaling, Counterfactual SFT doubles Q2 event-span sensitivity over $1\times$ Spliced ($0.45$ vs.\ $0.22$, $2.04\times$; $2.71\times$ over non-event tokens, with shuffling degrading MAE by $11.4\%$) and triples Q3$_{\text{dur}}$ event scaling over Base ($0.15$ to $0.51$). Because $50/50$ SFT also raises Q3$_{\text{dur}}$ reliance on \texttt{Last <t>} ($0.41$), $100\%$ spliced training trims this anchor to $0.32$ (mean ablation in Appendix~\ref{app:diag_tables}).

\paragraph{Two-step decoupling and attention decay.}
Querying $t_s$ and $t_e$ in separate passes on Base 9B recovers implied width elasticity ($E_t{=}0.72$ at $2$\,fps; $0.9\%$ inversions across $1/2$\,fps) because each boundary is tracked individually, but uncorrelated pass errors severely degrade mIoU (Table~\ref{tab:ablation_500}). Eager attention onto \texttt{<t seconds>} tokens likewise decays from the first to the second generated boundary in both output orders (Table~\ref{tab:attn_probe_full}), echoing recent endpoint-asymmetry findings \citep{zou2026finishstrong,du2026knowwhen}.

\section{Counterfactual Temporal SFT}
\label{sec:method}

\begin{figure*}[t]
  \centering
  \includegraphics[width=0.96\textwidth]{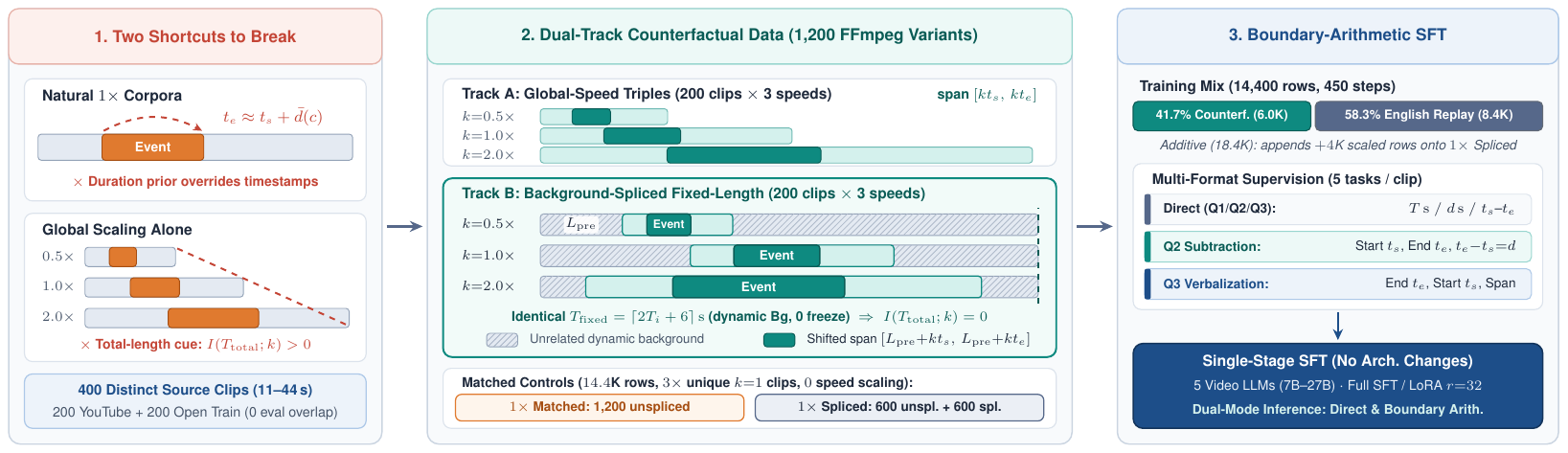}
  \caption{\textbf{Overview of Counterfactual Temporal SFT.} \textbf{(1)} Natural $1\times$ corpora encourage prior shortcuts ($t_e{\approx}t_s{+}\bar{d}(c)$); global scaling alone leaks speed via total length ($I(T_{\text{total}};k){>}0$). \textbf{(2)} Splitting $400$ clips into Global-Speed and Background-Spliced Fixed-Length triples ($I(T_{\text{total}};k){=}0$) breaks both shortcuts, benchmarked against budget-matched $1\times$ controls. \textbf{(3)} Single-stage SFT ($14.4\text{K}$ rows) pairs direct targets with explicit boundary arithmetic for dual-mode inference.}
  \label{fig:method_overview}
\end{figure*}

Breaking Duration-Prior Dominance and total-length shortcuts requires supervision where neither action semantics nor total duration predicts width. We introduce \textbf{Counterfactual Temporal SFT} (Figure~\ref{fig:method_overview}), a single-stage recipe requiring no architectural changes.

\subsection{Background-Spliced Counterfactual Data}
\label{sec:cf_data}

In natural $1.0\times$ corpora, action semantics carry commonsense duration priors \citep{zhou2019mctaco}, letting models approximate $t_e \approx t_s + \bar{d}(c)$. Globally rescaling clips ($T \to kT$) breaks action-duration coupling but introduces a secondary shortcut where total length co-varies with speed ($I(T_{\text{total}}; k) > 0$).

To break both shortcuts, we curate $400$ clips ($11\text{--}44\text{s}$, zero eval overlap; Appendix~\ref{app:impl}): $200$ YouTube shots (TransNetV2, \citealp{soucek2024transnetv2}; Gemini~3.8~Flash captions, \citealp{google2026gemini38flash}) and $200$ train clips ($160$ Charades-STA, \citealp{gao2017tall}; $40$ ActivityNet, \citealp{krishna2017dense}), rendered across $k \in \{0.5, 1.0, 2.0\}$ ($1{,}200$ FFmpeg variants) in two tracks:
\begin{itemize}[leftmargin=1.2em,itemsep=0.2pt,topsep=0.6pt]
  \item \textbf{Global-Speed Triples (200 clips):} Uniform rescaling ($T \to kT$, span $[k t_s, k t_e]$).
  \item \textbf{Background-Spliced Fixed-Length Triples (200 clips):} Embed the scaled clip at random offset $L_{\text{pre}} \ge 2\text{s}$ between unrelated dynamic training clips (zero freeze frames) to fix $T_{\text{fixed}} = \lceil 2 T_i + 6 \rceil\,\text{s}$, enforcing $I(T_{\text{total}}; k) = 0$ on shifted spans $[L_{\text{pre}} + k t_s,\, L_{\text{pre}} + k t_e]$.
\end{itemize}

Pairing these $6{,}000$ temporal rows ($1{,}200 \times 5$ tasks) with $8{,}400$ general English replay rows ($58.3\%$) yields $14{,}400$ rows ($450$ steps, batch $32$). At the same budget ($8{,}400$ replay + $1{,}200$ unique $k{=}1.0$ clips, $3\times$ clip diversity, zero scaling), we train \textbf{$1\times$ Matched} (all unspliced; five models) and \textbf{$1\times$ Spliced} ($600$ unspliced + $600$ spliced with the same $T_{\text{fixed}}$/$L_{\text{pre}}$ formula; 9B and GLM-4.6V) to isolate speed scaling from splice localization.

\subsection{Explicit Boundary-Arithmetic Supervision}
\label{sec:clock_arith_sft}

Each clip pairs direct Q1/Q2/Q3 targets with two concise formats: \textbf{Explicit Boundary Subtraction (Q2)} (\texttt{Start:} $t_s$\texttt{s,} \texttt{End:} $t_e$\texttt{s,} \texttt{Duration:} $t_e{-}t_s{=}d$\,\texttt{s}) and \textbf{Boundary Verbalization (Q3)} (\texttt{End:} $t_e$\texttt{s,} \texttt{Start:} $t_s$\texttt{s,} \texttt{Span:} $t_s$ \texttt{to} $t_e$\texttt{s}; Start-First matches in \S\ref{sec:ablations}). Retaining direct targets lets one checkpoint serve both zero-overhead \textbf{Direct} and \textbf{Boundary Arithmetic} decoding. We train five models for 1 epoch (full SFT on 9B and Qwen2.5-VL-7B; LoRA $r{=}32$ on GLM-4.6V, Gemma-4-26B, and 27B; \citealp{hu2022lora}).

\section{Experiments}
\label{sec:experiments}

\begin{figure*}[t]
  \centering
  \includegraphics[width=0.82\textwidth]{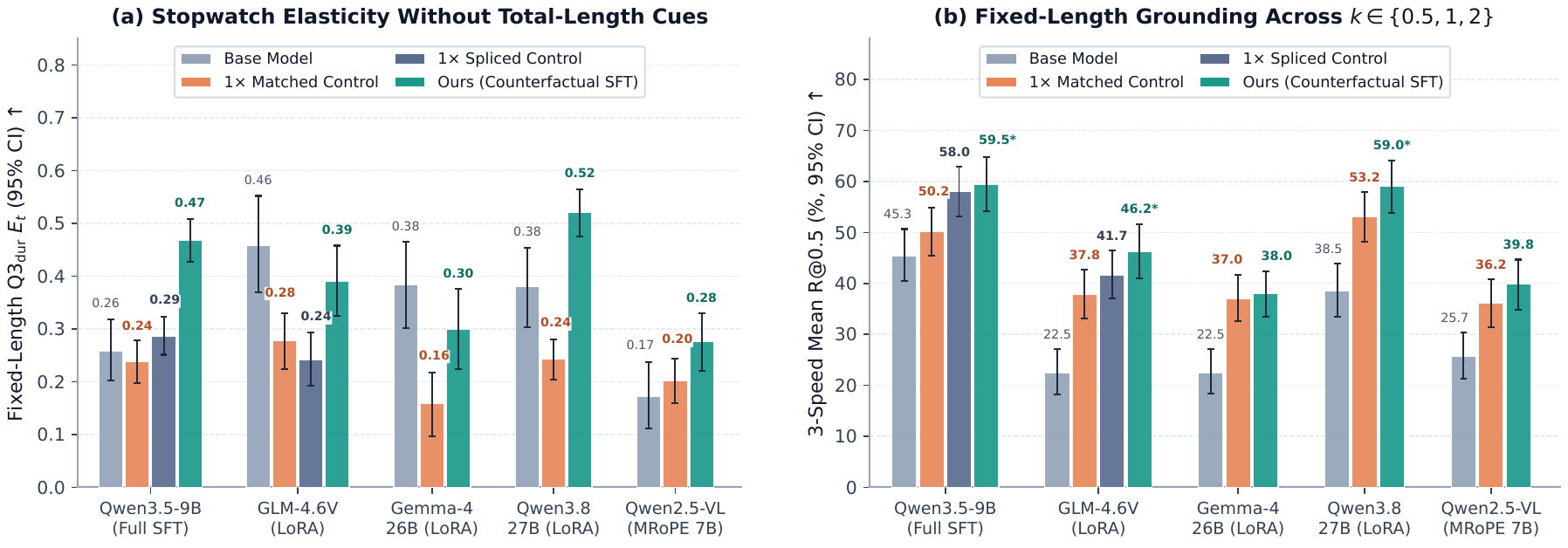}
  \caption{\textbf{Fixed-Length Streams ($T{=}75\text{s}$, $n{=}200, 1$\,fps, strict full-$n$, 95\% CIs).} \textbf{(a)} Q3$_{\text{dur}}$ $E_t$: $1\times$ Matched ($0.16\text{--}0.28$) and $1\times$ Spliced ($0.24\text{--}0.29$; evaluated on 9B/GLM) stall, while Ours lifts $E_t$ $1.36\times$--$2.15\times$ ($p{<}0.001$ vs.\ $1\times$ Spliced; Base GLM/Gemma sit in a noisy $22.5\%$ R@0.5 regime). \textbf{(b)} 3-speed Mean R@0.5: Ours beats Base, $1\times$ Matched ($^*p{<}0.001$; $p{=}0.051$ Qwen2.5-VL; $+1.0$\,pt Gemma-4), and $1\times$ Spliced ($p{=}0.015$ GLM).}
  \label{fig:cross_arch}
\end{figure*}

\begin{table*}[t]
\centering
\scriptsize
\renewcommand{\arraystretch}{0.83}
\setlength{\tabcolsep}{1.8pt}
\begin{tabular}{lccccccc}
\toprule
Model / Variant & $n$ & \makecell{Q2 $E_t$\\(1/2fps)} & \makecell{Q3$_{\text{dur}}$ $E_t$\\(1/2fps)} & \makecell{Q2 MAE$\downarrow$\\($1$\,fps, $k{=}1$/$2$, s)} & \makecell{$E_f$\\(Q2/Q3$_{\text{dur}}$)} & \makecell{$k{=}1$ mIoU\\(1/2fps)} & \makecell{R@0.5 ($1$\,fps)\\$k{=}0.5 / 1 / 2$ (Mean)} \\
\midrule
\textit{Const.\ Median ($7.10\text{s}$; Oracle-$k$: $7.10k$)}$^\dagger$ & 500 & 0.00 / 0.00 & -- & 2.49 / 9.01 (4.98) & 0.00 / 0.00 & -- & -- \\
\midrule
Qwen3.5-9B (Base) & 500 & 0.705 / 0.392 & 0.447 / 0.437 & 4.92 / 9.25 & +0.06 / $-$0.03 & 55.6 / 57.6 & 64.4 / 64.8 / 42.2 (57.1) \\
Qwen3.5-9B ($1\times$ Matched) & 500 & 0.534 / 0.528 & 0.557 / 0.518 & 2.19 / 4.77 & $-$0.10 / $-$0.08 & 61.5 / \textbf{63.7} & 64.0 / 74.4 / 68.4 (68.9) \\
Qwen3.5-9B ($1\times$ Spliced) & 500 & 0.493 / 0.495 & 0.502 / 0.499 & \textbf{1.99} / 5.33 & $-$0.10 / $-$0.10 & \textbf{62.3} / 62.9 & 64.0 / \textbf{76.0} / 67.0 (69.0) \\
Qwen3.5-9B (Ours, Direct) & 500 & \textbf{0.804 / 0.810} & 0.749 / 0.724 & 2.66 / 5.02 & +0.01 / $-$0.10 & 61.2 / 62.0 & 69.4 / 73.6 / 71.8 (71.6) \\
Qwen3.5-9B (Ours) & 500 & 0.765 / 0.754 & \textbf{0.777} / 0.769 & 2.64 / \textbf{4.69} & $-$0.11 / $-$0.10 & 60.7 / 61.3 & \textbf{70.4} / 74.8 / 71.8 (72.3$^*$) \\
Qwen3.5-9B (Ours, Additive 18.4K) & 500 & 0.761 / 0.764 & 0.775 / \textbf{0.779} & 2.47 / 4.70 & $-$0.09 / $-$0.09 & 61.0 / 62.4 & 69.4 / 75.8 / \textbf{72.4} (\textbf{72.5$^*$}) \\
\midrule
GLM-4.6V-Flash (Base) & 200 & 0.776 / 0.630 & 0.836 / 0.768 & 6.19 / 12.30 & $-$0.15 / $-$0.21 & 32.8 / 30.3 & 25.5 / 22.0 / 18.5 (22.0) \\
GLM-4.6V-Flash ($1\times$ Matched) & 200 & 0.763 / 0.724 & 0.842 / 0.752 & 3.42 / 6.18 & $-$0.16 / $-$0.33 & \textbf{52.4} / 54.0 & 54.5 / \textbf{58.5 / 61.5} (\textbf{58.2}) \\
GLM-4.6V-Flash ($1\times$ Spliced) & 200 & 0.704 / 0.660 & 0.727 / 0.651 & \textbf{3.12 / 5.73} & $-$0.19 / $-$0.25 & 50.1 / \textbf{54.3} & \textbf{56.0} / 54.5 / 59.0 (56.5) \\
GLM-4.6V-Flash (Ours) & 200 & \textbf{0.931 / 0.842} & \textbf{0.862 / 0.785} & 4.31 / 7.43 & $-$0.20 / $-$0.16 & 50.3 / 51.5 & 54.0 / 54.5 / 55.0 (54.5) \\
\midrule
Gemma-4-26B (Base) & 200 & 0.511 / 0.507 & \textbf{0.653 / 0.605} & 5.63 / 11.92 & +0.22 / $-$0.07 & 25.2 / 26.4 & 21.5 / 16.5 / 14.5 (17.5) \\
Gemma-4-26B ($1\times$ Matched) & 200 & 0.531 / \textbf{0.568} & 0.414 / 0.437 & \textbf{2.95 / 6.76} & $-$0.15 / $-$0.07 & \textbf{51.4 / 50.4} & \textbf{56.0 / 60.5} / 37.5 (\textbf{51.3}) \\
Gemma-4-26B (Ours) & 200 & \textbf{0.641} / 0.550 & 0.645 / 0.595 & 4.10 / 8.57 & $-$0.01 / $-$0.13 & 46.6 / 46.9 & 49.5 / 45.5 / \textbf{38.5} (44.5) \\
\midrule
Qwen3.8-27B (Base) & 200 & 0.644 / 0.646 & 0.531 / 0.583 & 4.49 / 8.83 & +0.03 / $-$0.02 & 52.7 / 54.4 & 44.5 / 56.5 / 51.0 (50.7) \\
Qwen3.8-27B ($1\times$ Matched) & 200 & 0.476 / 0.504 & 0.489 / 0.508 & \textbf{2.39} / 6.11 & $-$0.07 / $-$0.06 & \textbf{58.2 / 61.4} & 56.0 / \textbf{68.0} / 61.5 (61.8) \\
Qwen3.8-27B (Ours) & 200 & \textbf{0.845 / 0.897} & \textbf{0.840 / 0.868} & 2.64 / \textbf{5.20} & $-$0.02 / $-$0.07 & 57.4 / 60.5 & \textbf{66.5} / 65.5 / \textbf{67.5} (\textbf{66.5$^*$}) \\
\midrule
Qwen2.5-VL-7B (Base, MRoPE) & 200 & 0.320 / 0.894$^\S$ & 0.244 / 0.381 & 6.33 / 9.80 & +0.48 / +0.06 & 45.3 / 50.1 & 44.0 / 50.0 / 27.0 (40.3) \\
Qwen2.5-VL-7B ($1\times$ Matched) & 200 & 0.349 / 0.362 & 0.347 / 0.400 & \textbf{2.65 / 6.07} & $-$0.03 / $-$0.07 & \textbf{51.2 / 51.3} & 47.5 / \textbf{57.0 / 40.5} (48.3) \\
Qwen2.5-VL-7B (Ours) & 200 & \textbf{0.514 / 0.477} & \textbf{0.535 / 0.607} & 3.19 / 6.36 & +0.03 / +0.04 & 48.7 / 51.0 & \textbf{54.5} / 55.5 / 39.0 (\textbf{49.7}) \\
\bottomrule
\end{tabular}
\caption{Main Charades-STA results across five Video LLMs (strict full-$n$; Boundary-Arithmetic decoding unless marked Direct; Direct in Table~\ref{tab:direct_full}). Bold marks best valid value per group ($^\S$$k{=}0.5$ collapse, Table~\ref{tab:phenomenon}). $^\dagger$Parenthetical $4.98\text{s}$ is $n{=}500$ Oracle-$k$ $k{=}2$ MAE ($n{=}200$ Median: $2.57/9.15\text{s}$; Oracle-$k$: $5.15\text{s}$). $^*$Paired bootstrap vs.\ $1\times$ Matched / Spliced: $p{=}0.002/0.003$ (9B), $p{=}0.003/0.001$ (Additive), $p{=}0.019$ (27B).}
\label{tab:main_train}
\end{table*}

\begin{table*}[t]
\centering
\scriptsize
\renewcommand{\arraystretch}{0.79}
\setlength{\tabcolsep}{3.0pt}
\begin{tabular}{lcccccc}
\toprule
\multicolumn{7}{l}{\textbf{Fixed-Length Background-Spliced Streams} ($T{=}75\text{s}$ across $k{\in}\{0.5,1,2\}$, $n{=}200, 1$\,fps; Control $\to$ Ours, strict full-$n$)} \\
Model (Base Q3$_{\text{dur}}$ / Mean R@0.5) & Q2 $E_t$ & Q3$_{\text{dur}}$ $E_t$ & Q2 MAE$\downarrow$ ($k{=}1$/$2$, s) & $k{=}1$ mIoU & $k{=}0.5$ R@0.5 & Mean R@0.5 \\
\midrule
Qwen3.5-9B (0.259 / 45.3) vs.\ $1\times$ Matched & 0.229$\to$\textbf{0.450} & 0.238$\to$\textbf{0.469} & \textbf{3.45/5.59}$\to$3.60/5.74 & 55.1$\to$\textbf{57.6} & 29.5$\to$\textbf{52.0} & 50.2$\to$\textbf{59.5$^*$} \\
\quad vs.\ $1\times$ Spliced (9B) & 0.229$\to$\textbf{0.450} & 0.287$\to$\textbf{0.469$^\dagger$} & \textbf{2.49}/6.20$\to$3.60/\textbf{5.74} & \textbf{57.8}$\to$57.6 & 45.5$\to$\textbf{52.0} & 58.0$\to$\textbf{59.5} \\
GLM-4.6V (0.458 / 22.5) vs.\ $1\times$ Matched & 0.290$\to$\textbf{0.391} & 0.278$\to$\textbf{0.391} & 4.79/7.41$\to$\textbf{4.44/6.95} & 42.2$\to$\textbf{46.8} & 18.0$\to$\textbf{35.0} & 37.8$\to$\textbf{46.2$^*$} \\
\quad vs.\ $1\times$ Spliced (GLM) & 0.280$\to$\textbf{0.391} & 0.242$\to$\textbf{0.391$^\dagger$} & \textbf{3.96/6.73}$\to$4.44/6.95 & 45.0$\to$\textbf{46.8} & 26.0$\to$\textbf{35.0} & 41.7$\to$\textbf{46.2$^\S$} \\
Gemma-4-26B (0.385 / 22.5) vs.\ $1\times$ Matched & 0.196$\to$\textbf{0.316} & 0.159$\to$\textbf{0.300} & \textbf{3.41/7.94}$\to$4.14/9.53 & 40.6$\to$\textbf{42.8} & 43.0$\to$\textbf{44.0} & 37.0$\to$\textbf{38.0} \\
Qwen3.8-27B (0.380 / 38.5) vs.\ $1\times$ Matched & 0.202$\to$\textbf{0.505} & 0.242$\to$\textbf{0.521} & \textbf{2.71}/6.50$\to$3.27/\textbf{6.13} & 53.3$\to$\textbf{53.9} & 39.5$\to$\textbf{49.0} & 53.2$\to$\textbf{59.0$^*$} \\
Qwen2.5-VL (0.172 / 25.7) vs.\ $1\times$ Matched & 0.179$\to$\textbf{0.309} & 0.203$\to$\textbf{0.276} & \textbf{3.83/6.62}$\to$4.53/6.92 & 41.8$\to$\textbf{44.1} & 27.0$\to$\textbf{29.5} & 36.2$\to$\textbf{39.8} \\
\textit{Time-R1-7B (RLVR on Qwen2.5-VL, Direct)} & 0.567 & 0.216 & 10.01 / 13.08 & 39.8 & 9.0 & 33.8 \\
\midrule
\multicolumn{7}{l}{\textbf{OOD Distribution Shift: Charades-CD} ($n{=}500, k{=}1, 1$\,fps; Base / $1\times$ Matched / Ours, strict full-$n$)} \\
Model & \multicolumn{2}{c}{Q2 MAE$\downarrow$ (s)} & \multicolumn{2}{c}{mIoU} & \multicolumn{2}{c}{R@0.5 (\%)} \\
\midrule
Qwen3.5-9B (Full SFT) & \multicolumn{2}{c}{5.94 / \textbf{3.49} / 4.04} & \multicolumn{2}{c}{49.3 / 51.6 / \textbf{51.7}} & \multicolumn{2}{c}{56.0 / 58.0 / \textbf{59.4}} \\
GLM-4.6V-Flash (LoRA) & \multicolumn{2}{c}{6.74 / \textbf{4.21} / 5.87} & \multicolumn{2}{c}{30.9 / 45.4 / \textbf{45.7}} & \multicolumn{2}{c}{21.4 / \textbf{49.0} / 48.8} \\
Gemma-4-26B (LoRA) & \multicolumn{2}{c}{6.84 / \textbf{4.13} / 6.00} & \multicolumn{2}{c}{24.6 / \textbf{42.2} / 41.2} & \multicolumn{2}{c}{17.8 / \textbf{43.4} / 39.4} \\
Qwen3.8-27B (LoRA) & \multicolumn{2}{c}{5.81 / \textbf{3.40} / 3.76} & \multicolumn{2}{c}{51.0 / \textbf{52.1} / 50.1} & \multicolumn{2}{c}{53.6 / \textbf{60.6} / 60.2} \\
Qwen2.5-VL-7B (Full SFT) & \multicolumn{2}{c}{6.69 / \textbf{3.45} / 4.14} & \multicolumn{2}{c}{41.0 / \textbf{45.5} / 44.1} & \multicolumn{2}{c}{43.4 / \textbf{48.8} / 46.6} \\
\bottomrule
\end{tabular}
\caption{\textbf{Top:} Fixed-Length Streams ($T{=}75\text{s}$, $I(T_{\text{total}};k){=}0$), Control $\to$ Ours (Base Q3$_{\text{dur}}$/R@0.5 in parentheses; strict full-$n$). $^*p{<}0.001$ vs.\ $1\times$ Matched ($p{=}0.051$ Qwen2.5-VL); $^\dagger p{<}0.001$ vs.\ $1\times$ Spliced; $^\S p{=}0.015$. \textbf{Bottom:} Charades-CD \citep{yuan2021closer} (9B Additive: $53.2/61.0\%$; $1\times$ Spliced: $52.6/59.0\%$ 9B, $45.7/50.2\%$ GLM; $120\text{--}150\text{s}$ in Table~\ref{tab:ext_gen}).}
\label{tab:ood}
\end{table*}

\begin{table*}[t]
\centering
\scriptsize
\renewcommand{\arraystretch}{0.79}
\setlength{\tabcolsep}{2.4pt}
\begin{tabular}{lccccccc}
\toprule
Qwen3.5-9B Ablation ($n{=}500$ trim.; $200$ Fixed) & Fail (\%) & \makecell{Q2 $E_t$\\(1/2fps)} & \makecell{Q3$_{\text{dur}}$ $E_t$\\(1/2fps)} & \makecell{Q2 MAE$\downarrow$\\(1fps, $k{=}1$/$2$, s)} & \makecell{$k{=}0.5$/$1$\\mIoU (1fps)} & \makecell{$k{=}2$ R@0.5\\(1/2fps)} & \makecell{Fixed-Len.\\Q3$_{\text{dur}}$ $E_t$} \\
\midrule
Base Qwen3.5-9B (Direct) & 0.0 & 0.705 / 0.392 & 0.447 / 0.437 & 4.92 / 9.25 & 56.7 / 55.6 & 42.2 / 42.4 & 0.259 \\
+ Native Thinking ($8{,}192$ tok, $n{=}50$) & 5.2 & 0.588 / 0.605 & 0.518 / 0.509 & 4.28 / 10.11 & -- / 52.8 & 30.0 / 38.0 & -- \\
+ Format-Template Prompting (No Train) & 0.0 & 0.488 / 0.458 & 0.485 / 0.433 & 3.09 / 8.16 & -- / 46.3 & 36.8 / 35.4 & -- \\
+ Two-Step Decoupled ($2\times$ passes) & 0.9 & -- & 0.593 / 0.720 & -- & -- / 41.2 & 28.0 / 29.6 & -- \\
\midrule
$1\times$ Matched (Direct) & 0.0 & 0.432 / 0.409 & 0.485 / 0.458 & 2.16 / 6.53 & 55.8 / 61.7 & 57.6 / 58.4 & -- \\
$1\times$ Matched & 0.0 & 0.534 / 0.528 & 0.557 / 0.518 & 2.19 / 4.77 & 55.2 / 61.5 & 68.4 / 67.8 & 0.238 \\
$1\times$ Spliced & 0.0 & 0.493 / 0.495 & 0.502 / 0.499 & \textbf{1.99} / 5.33 & 55.7 / \textbf{62.3} & 67.0 / 65.8 & 0.287 \\
Direct-Only Counterfactual SFT ($0\%$ Arith.) & 0.0 & 0.673 / 0.674 & 0.666 / 0.665 & 2.53 / 6.19 & 59.6 / 58.9 & 62.0 / 62.4 & 0.367 \\
Global-Speed Only (No Splice) & 0.0 & \textbf{0.857 / 0.859} & \textbf{0.838 / 0.845} & 2.49 / 4.72 & 58.8 / 60.2 & 72.2 / \textbf{74.0} & 0.330 \\
$100\%$ Background-Spliced ($0\%$ Global) & 0.0 & 0.619 / 0.604 & 0.645 / 0.648 & 2.38 / \textbf{4.62} & 57.5 / 59.3 & 66.2 / 67.4 & 0.425 \\
Web-Only ($0$ Charades/ActivityNet) & $<$0.1 & 0.706 / 0.652 & 0.715 / 0.673 & 3.05 / 7.37 & 54.7 / 51.6 & 48.2 / 43.0 & 0.418 \\
Start-First Boundary Order & 0.0 & 0.798 / 0.805 & 0.762 / 0.775 & 2.80 / 4.79 & \textbf{59.7} / 61.5 & 72.0 / 70.4 & 0.458 \\
\textbf{Ours: Counterfactual Temporal SFT} & 0.0 & 0.765 / 0.754 & 0.777 / 0.769 & 2.64 / 4.69 & 59.2 / 60.7 & 71.8 / 69.4 & 0.469 \\
\textbf{Ours (Additive, 18.4K)} & 0.0 & 0.761 / 0.764 & 0.775 / 0.779 & 2.47 / 4.70 & 58.7 / 61.0 & \textbf{72.4} / 72.6 & \textbf{0.491} \\
\bottomrule
\end{tabular}
\caption{Component ablations on Qwen3.5-9B at matched $14{,}400$-row budget (plus additive $18.4\text{K}$ union; Boundary-Arithmetic unless marked Direct; \S\ref{sec:ablations}). Fail is parse-failure rate (\%; Two-Step: $t_e{<}t_s$ inversions across $1/2$\,fps; Web-Only: $1/9{,}000$); rightmost column is Fixed-Length ($T{=}75\text{s}, n{=}200$; $100\%$ Spliced: $61.5\%$ 3-speed R@0.5, $p{=}0.007$ vs.\ $1\times$ Spliced; Direct-Only/Web-Only use static padding, App.~\ref{app:impl}).}
\label{tab:ablation_500}
\end{table*}

\subsection{Cross-Family Recovery vs.\ Matched Controls}
\label{sec:main_results}

We train five Video LLMs (7B--27B; 450 steps, $40\text{--}150$\,min on $8{\times}\text{H200}$; Appendix~\ref{app:impl}) alongside budget-matched $1\times$ controls (Table~\ref{tab:main_train}). At the matched $14.4\text{K}$ budget, $1\times$ controls enjoy $3\times$ greater unique clip diversity and lower $k{=}1$ MAE (plus higher trimmed R@0.5 on GLM-4.6V and Gemma-4), but remain under-scaled in elasticity. Counterfactual Temporal SFT improves $1$\,fps Q3$_{\text{dur}}$ elasticity over $1\times$ Matched across all five models and lifts 3-speed R@0.5 on Qwen3.5-9B ($72.3\%$, $p{\le}0.003$ vs.\ both controls), Qwen3.8-27B ($66.5\%$, $p{=}0.019$), and Qwen2.5-VL. Appending the $4\text{K}$ scaled rows onto $1\times$ Spliced---our recommended practical recipe, \textbf{Ours (Additive, 18.4K)} ($575$ steps)---eliminates the $k{=}1$ diversity trade-off ($75.8\%$ $k{=}1$, $72.5\%$ 3-speed R@0.5).

\paragraph{Measuring duration vs.\ ``prior $\times k$'' and Direct decoding.}
Replacing predicted widths with an \emph{Oracle-$k$ constant} ($\hat{t}_{\text{mid}} \pm 3.55k$) beats Base 9B at $k{=}2$ ($54.2$ vs.\ $44.7$ mIoU), but Ours beats this oracle across every speed on 9B and 27B while raising within-speed width correlation (Spearman $\rho(\hat{w}, d^*)$ rises from $0.42\text{--}0.47$ to $0.52\text{--}0.56$ on 9B, and up to $0.58$ on 27B). Zero-overhead Direct decoding (Table~\ref{tab:direct_full}) even lowers $k{=}2$ MAE below Boundary Arithmetic on all three LoRA models, reaching $4.80\text{s}$ on 27B and beating the $5.15\text{s}$ oracle, showing that boundary supervision internalizes during training.

\subsection{Fixed-Length Streams, OOD, and Medium-to-Long Video}
\label{sec:ood}

\paragraph{Fixed-length background-spliced streams.}
Embedding scaled clips inside disjoint test backgrounds at fixed $T{=}75\text{s}$ ($I(T_{\text{total}}; k){=}0$; Figure~\ref{fig:cross_arch}, Table~\ref{tab:ood}) collapses $1\times$ Matched across all five models. Dynamic $k{=}1$ splicing ($1\times$ Spliced) improves normal-speed localization but leaves elasticity low on 9B ($0.287$ vs.\ Ours $0.469$, $p{<}0.001$) and GLM-4.6V ($0.242$ vs.\ $0.391$, $p{<}0.001$, with a $4.5$-point R@0.5 gain, $p{=}0.015$). Across all five architectures, Ours lifts Q3$_{\text{dur}}$ elasticity $1.36\times$--$2.15\times$ over $1\times$ Matched and improves 3-speed R@0.5 by $3.6$ to $9.3$ points on four models ($p{<}0.001$ on 9B, GLM-4.6V, and 27B) and $1.0$ point on Gemma-4. On GLM-4.6V and Gemma-4, Ours remains below Base's noisy elasticity while nearly doubling grounding.

\paragraph{Frame-matched and non-uniform keyframe tests.}
Holding \emph{both} stream length ($75\text{s}$) and exact event frame counts fixed rules out frame counting as an explanation (Table~\ref{tab:bitid_full}): Base and $1\times$ Spliced remain under-scaled, whereas Ours and Additive lift Q3$_{\text{dur}}$ elasticity to $0.58\text{--}0.61$ and improve 3-speed grounding ($p{\le}0.032$). Under non-uniform sampling (Table~\ref{tab:nonuniform}), fine-tuning eliminates Base's local frame-density bias, and on motion-based keyframes Ours nearly doubles interval elasticity over $1\times$ Spliced ($0.44$ to $0.77$, $p{<}0.001$) while lifting grounding accuracy.

\paragraph{OOD shifts and medium-to-long videos.}
On Charades-CD ($k{=}1$; Table~\ref{tab:ood}), all five fine-tuned models outperform Base in MAE and R@0.5, while $1\times$ Matched keeps the budget-matched $k{=}1$ edge on four models; Ours leads 9B ($59.4\%$), and 9B Additive reaches $61.0\%$ while leading or tying all eight $2\times$ slow-motion metrics (Table~\ref{tab:real_slowmo}). On $120\text{--}150\text{s}$ ActivityNet and QVHighlights clips (Table~\ref{tab:ext_gen}), Ours outperforms $1\times$ Matched across all ActivityNet metrics and all $k{=}2$ QVHighlights metrics, though $k{=}1$ width MAE still reflects our shorter $11\text{--}44\text{s}$ training clips. Finally, Ours generalizes cleanly to unseen speeds ($k{\in}\{0.33,1.5,3\}$, reaching $0.80$ elasticity; Table~\ref{tab:ext_gen}), and pure web training transfers zero-shot to CharadesTimeLens (Table~\ref{tab:chartl_full}).

\subsection{Ablations and General Capabilities}
\label{sec:ablations}

Table~\ref{tab:ablation_500} isolates each design choice on Qwen3.5-9B at the matched $14.4\text{K}$ budget:
\begin{itemize}[leftmargin=1.0em,itemsep=0pt,topsep=0.4pt]
  \item \textbf{Inference heuristics trail training.} Prompting, two-step decoupling ($28.0\%$ $k{=}2$ R@0.5), and 8K thinking all underperform Base in grounding.
  \item \textbf{Counterfactuals and arithmetic are complementary.} Both $1\times$ controls stall on fixed-length streams, while removing boundary arithmetic drops $k{=}2$ R@0.5 by nearly $10$ points and hurts MAE by $1.5\text{s}$.
  \item \textbf{Global and spliced triples balance regimes.} Global-Only peaks on trimmed clips but collapses on fixed-length streams ($0.330$); $100\%$ Spliced trims \texttt{Last <t>} reliance and peaks at $61.5\%$ fixed-length R@0.5 ($p{=}0.007$) with lower trimmed elasticity; our $50/50$ mix balances both regimes, Additive further raises fixed-length elasticity ($0.491$), and Start-First matches End-First.
  \item \textbf{Web-Only zero-shot transfer.} Pure web training preserves strong elasticity ($0.72$ trimmed, $0.42$ fixed-length) and lifts CharadesTimeLens R@0.5 to $51.0\%$.
\end{itemize}

\begin{table}[t]
\centering
\scriptsize
\renewcommand{\arraystretch}{0.80}
\setlength{\tabcolsep}{2.5pt}
\begin{tabular}{lcc}
\toprule
Model (Base$\to$Ours) & \textsc{TempCompass} ($p$) & \textsc{MMBench} ($p$) \\
\midrule
Qwen3.5-9B (Full) & 75.95 $\to$ 77.28 (0.071) & 90.0 $\to$ 89.2 (0.31) \\
GLM-4.6V-Flash (LoRA) & 73.80 $\to$ 73.23 (0.56) & 88.2 $\to$ 87.0 (0.081) \\
Gemma-4-26B (LoRA) & 70.25 $\to$ 71.33 (0.28) & 87.7 $\to$ 88.6 (0.27) \\
Qwen3.8-27B (LoRA) & 77.03 $\to$ \textbf{79.11} (0.003) & 87.7 $\to$ \textbf{92.3} ($<$0.001) \\
Qwen2.5-VL-7B (Full) & 71.71 $\to$ \textbf{72.97} (0.038) & 85.4 $\to$ 85.4 (1.00) \\
\bottomrule
\end{tabular}
\caption{General capability preservation on \textsc{TempCompass} ($1{,}580$ Qs; \citealp{liu2024tempcompass}) and \textsc{MMBench} ($1{,}000$ Qs; \citealp{liu2024mmbench}), two-sided McNemar $p$ (Table~\ref{tab:tc_dims}). Bold marks $p{<}0.05$ gains; zero significant drops ($p{\ge}0.081$).}
\label{tab:cross_bench}
\end{table}

\paragraph{General benchmarks.}
In Table~\ref{tab:cross_bench}, no model degrades significantly on \textsc{TempCompass} ($p{\ge}0.56$) or \textsc{MMBench} ($p{\ge}0.081$), while Qwen3.8-27B and Qwen2.5-VL improve significantly, with only a small (${\sim}1.9$-point) dip on \textsc{TempCompass} Speed for three models and a $3.3$-point Direction dip on GLM-4.6V (Table~\ref{tab:tc_dims}).

\section{Conclusion}
\label{sec:conclusion}

We documented a Wall-Clock vs.\ Stopwatch dissociation across nine Video LLMs (three families, including RLVR Time-R1-7B): models track instants and text timelines reliably, but fall back on duration priors and global scale cues for visual spans. Counterfactual Temporal SFT combines global and spliced speed counterfactuals with boundary arithmetic to lift event-span scaling and fixed-length grounding across five models over $1\times$ controls (alongside frame-matched and keyframe gains on 9B) without harming general benchmarks.

\section*{Limitations}
Our counterfactual training clips have short-to-medium durations ($11\text{--}44\text{s}$), so extending background-spliced counterfactuals to multi-minute uncut streams---where $k{=}1$ (and ActivityNet $k{=}2$) width MAE on $120\text{--}150\text{s}$ benchmarks remains above Base---is an important direction for future work. Although Counterfactual Temporal SFT substantially improves timestamp scaling, fixed-length elasticity ($0.28\text{--}0.52$; up to $0.61$ when event frames are held bit-identical) remains below the ideal $1.0$, and training at fixed $2.0$\,fps introduces mild frame-rate drift and a small (${\sim}1.9$-point) \textsc{TempCompass} Speed dip on three models. Model interfaces and parameter budgets also affect headroom: Gemma-4-26B's integer \texttt{mm:ss} interface limits sub-second resolution at $k{=}0.5$, and additive counterfactual pools (verified on 9B) were not separately run for LoRA GLM-4.6V and Gemma-4. Finally, web training clips are captioned by Gemini~3.8~Flash without human re-annotation, and fine-tuning results use a single random seed; multi-seed variance studies and RL-based counterfactual objectives remain for future work.

\section*{Ethical Considerations}
All experiments use publicly available open-weight Video LLMs, established research benchmarks (Charades-STA, Charades-CD, CharadesTimeLens, ActivityNet, QVHighlights, \textsc{TempCompass}, \textsc{MMBench}), and public YouTube clips verified for zero benchmark overlap. We release source IDs, annotation scripts, and counterfactual rendering code rather than redistributing third-party videos.

{\sloppy\bibliography{custom}}

@misc{qwen2026qwen35,
  title = {{Qwen3.5}: Towards Native Multimodal Agents},
  author = {{Qwen Team}},
  year = {2026},
  howpublished = {\url{https://qwen.ai/blog?id=qwen3.5}},
  url = {https://qwen.ai/blog?id=qwen3.5}
}

@misc{qwen2026qwen38,
  title = {{Qwen3.8-27B}: Open-Weight Multimodal Model Card},
  author = {{Qwen Team}},
  year = {2026},
  howpublished = {\url{https://huggingface.co/Qwen/Qwen3.8-27B}},
  url = {https://huggingface.co/Qwen/Qwen3.8-27B}
}

@misc{glm2025glm46v,
  title = {{GLM-4.6V-Flash}: Multimodal Vision-Language Model Card},
  author = {{GLM-V Team}},
  year = {2025},
  howpublished = {\url{https://huggingface.co/zai-org/GLM-4.6V-Flash}},
  url = {https://huggingface.co/zai-org/GLM-4.6V-Flash}
}

@article{gemma2026gemma4,
  title = {{Gemma 4} Technical Report},
  author = {{Gemma Team} and {Google DeepMind}},
  journal = {arXiv preprint arXiv:2607.02770},
  year = {2026},
  url = {https://arxiv.org/abs/2607.02770}
}

@misc{google2026gemini38flash,
  title = {{Gemini 3.8 Flash}: Fast Multimodal Reasoning Model},
  author = {{Google DeepMind}},
  year = {2026},
  howpublished = {\url{https://deepmind.google/models/model-cards/gemini-3-8-flash/}},
  url = {https://deepmind.google/models/model-cards/gemini-3-8-flash/}
}

@inproceedings{otani2020uncovering,
  title = {Uncovering Hidden Challenges in Query-Based Video Moment Retrieval},
  author = {Mayu Otani and Yuta Nakashima and Esa Rahtu and Janne Heikkil{\"a}},
  booktitle = {Proceedings of the 31st British Machine Vision Conference (BMVC)},
  year = {2020},
  url = {https://arxiv.org/abs/2009.00325}
}

@inproceedings{yuan2021closer,
  title = {A Closer Look at Temporal Sentence Grounding in Videos: Dataset and Metric},
  author = {Yitian Yuan and Xiaohan Lan and Xin Wang and Long Chen and Zhi Wang and Wenwu Zhu},
  booktitle = {Proceedings of the 2nd International Workshop on Human-centric Multimedia Analysis (HuMA @ ACM MM)},
  year = {2021},
  doi = {10.1145/3475723.3484247}
}

@inproceedings{goyal2017making,
  title = {Making the {V} in {VQA} Matter: Elevating the Role of Image Understanding in Visual Question Answering},
  author = {Yash Goyal and Tejas Khot and Douglas Summers-Stay and Dhruv Batra and Devi Parikh},
  booktitle = {Proceedings of the IEEE Conference on Computer Vision and Pattern Recognition (CVPR)},
  year = {2017},
  doi = {10.1109/cvpr.2017.670}
}

@inproceedings{leng2024vcd,
  title = {Mitigating Object Hallucinations in Large Vision-Language Models through Visual Contrastive Decoding},
  author = {Sicong Leng and Hang Zhang and Guanzheng Chen and Xin Li and Shijian Lu and Chunyan Miao and Lidong Bing},
  booktitle = {Proceedings of the IEEE/CVF Conference on Computer Vision and Pattern Recognition (CVPR)},
  year = {2024},
  doi = {10.1109/cvpr52733.2024.01316}
}

@article{bai2025qwen3vl,
  title = {{Qwen3-VL} Technical Report},
  author = {Shuai Bai and Yuxuan Cai and Ruizhe Chen and Keqin Chen and Xionghui Chen and Zesen Cheng and Lianghao Deng and Wei Ding and Chang Gao and Chunjiang Ge and Wenbin Ge and Zhifang Guo and Qidong Huang and Jie Huang and Fei Huang and Binyuan Hui and Shutong Jiang and Zhaohai Li and Mingsheng Li and Mei Li and Kaixin Li and Zicheng Lin and Junyang Lin and Xuejing Liu and Jiawei Liu and Chenglong Liu and Yang Liu and Dayiheng Liu and Shixuan Liu and Dunjie Lu and Ruilin Luo and Chenxu Lv and Rui Men and Lingchen Meng and Xuancheng Ren and Xingzhang Ren and Sibo Song and Yuchong Sun and Jun Tang and Jianhong Tu and Jianqiang Wan and Peng Wang and Pengfei Wang and Qiuyue Wang and Yuxuan Wang and Tianbao Xie and Yiheng Xu and Haiyang Xu and Jin Xu and Zhibo Yang and Mingkun Yang and Jianxin Yang and An Yang and Bowen Yu and Fei Zhang and Hang Zhang and Xi Zhang and Bo Zheng and Humen Zhong and Jingren Zhou and Fan Zhou and Jing Zhou and Yuanzhi Zhu and Ke Zhu},
  journal = {arXiv preprint arXiv:2511.21631},
  year = {2025},
  url = {https://arxiv.org/abs/2511.21631}
}

@article{bai2025qwen25vl,
  title = {{Qwen2.5-VL} Technical Report},
  author = {Shuai Bai and Keqin Chen and Xuejing Liu and Jialin Wang and Wenbin Ge and Sibo Song and Kai Dang and Peng Wang and Shijie Wang and Jun Tang and Humen Zhong and Yuanzhi Zhu and Mingkun Yang and Zhaohai Li and Jianqiang Wan and Pengfei Wang and Wei Ding and Zheren Fu and Yiheng Xu and Jiabo Ye and Xi Zhang and Tianbao Xie and Zesen Cheng and Hang Zhang and Zhibo Yang and Haiyang Xu and Junyang Lin},
  journal = {arXiv preprint arXiv:2502.13923},
  year = {2025},
  url = {https://arxiv.org/abs/2502.13923}
}

@article{wang2024qwen2vl,
  title = {{Qwen2-VL}: Enhancing Vision-Language Model's Perception of the World at Any Resolution},
  author = {Peng Wang and Shuai Bai and Sinan Tan and Shijie Wang and Zhihao Fan and Jinze Bai and Keqin Chen and Xuejing Liu and Jialin Wang and Wenbin Ge and Yang Fan and Kai Dang and Mengfei Du and Xuancheng Ren and Rui Men and Dayiheng Liu and Chang Zhou and Jingren Zhou and Junyang Lin},
  journal = {arXiv preprint arXiv:2409.12191},
  year = {2024},
  url = {https://arxiv.org/abs/2409.12191}
}

@article{li2024llavaov,
  title = {{LLaVA-OneVision}: Easy Visual Task Transfer},
  author = {Bo Li and Yuanhan Zhang and Dong Guo and Renrui Zhang and Feng Li and Hao Zhang and Kaichen Zhang and Peiyuan Zhang and Yanwei Li and Ziwei Liu and Chunyuan Li},
  journal = {Transactions on Machine Learning Research (TMLR)},
  year = {2025},
  url = {https://arxiv.org/abs/2408.03326}
}

@inproceedings{ren2024timechat,
  title = {{TimeChat}: A Time-sensitive Multimodal Large Language Model for Long Video Understanding},
  author = {Shuhuai Ren and Linli Yao and Shicheng Li and Xu Sun and Lu Hou},
  booktitle = {Proceedings of the IEEE/CVF Conference on Computer Vision and Pattern Recognition (CVPR)},
  year = {2024},
  doi = {10.1109/cvpr52733.2024.01357}
}

@inproceedings{huang2024lita,
  title = {{LITA}: Language Instructed Temporal-Localization Assistant},
  author = {De-An Huang and Shijia Liao and Subhashree Radhakrishnan and Hongxu Yin and Pavlo Molchanov and Zhiding Yu and Jan Kautz},
  booktitle = {Computer Vision -- ECCV 2024},
  year = {2024},
  doi = {10.1007/978-3-031-73039-9_12}
}

@inproceedings{guo2025vtgllm,
  title = {{VTG-LLM}: Integrating Timestamp Knowledge into Video {LLMs} for Enhanced Video Temporal Grounding},
  author = {Yongxin Guo and Jingyu Liu and Mingda Li and Dingxin Cheng and Xiaoying Tang and Dianbo Sui and Qingbin Liu and Xi Chen and Kevin Zhao},
  booktitle = {Proceedings of the AAAI Conference on Artificial Intelligence},
  year = {2025},
  url = {https://arxiv.org/abs/2405.13382}
}

@inproceedings{wu2025numpro,
  title = {Number it: Temporal Grounding Videos like Flipping {Manga}},
  author = {Yongliang Wu and Xinting Hu and Yuyang Sun and Yizhou Zhou and Wenbo Zhu and Fengyun Rao and Bernt Schiele and Xu Yang},
  booktitle = {Proceedings of the IEEE/CVF Conference on Computer Vision and Pattern Recognition (CVPR)},
  year = {2025},
  doi = {10.1109/cvpr52734.2025.01284}
}

@article{chen2024timemarker,
  title = {{TimeMarker}: A Versatile {Video-LLM} for Long and Short Video Understanding with Superior Temporal Localization Ability},
  author = {Shimin Chen and Xiaohan Lan and Yitian Yuan and Zequn Jie and Lin Ma},
  journal = {arXiv preprint arXiv:2411.18211},
  year = {2024},
  url = {https://arxiv.org/abs/2411.18211}
}

@inproceedings{deng2024seq2time,
  title = {{Seq2Time}: Sequential Knowledge Transfer for Video {LLM} Temporal Grounding},
  author = {Andong Deng and Zhongpai Gao and Anwesa Choudhuri and Benjamin Planche and Meng Zheng and Bin Wang and Terrence Chen and Chen Chen and Ziyan Wu},
  booktitle = {Proceedings of the IEEE/CVF Conference on Computer Vision and Pattern Recognition (CVPR)},
  year = {2025},
  url = {https://arxiv.org/abs/2411.16932}
}

@inproceedings{zhang2026timelens,
  title = {{TimeLens}: Rethinking Video Temporal Grounding with Multimodal {LLMs}},
  author = {Jun Zhang and Teng Wang and Yuying Ge and Yixiao Ge and Xinhao Li and Ying Shan and Limin Wang},
  booktitle = {Proceedings of the IEEE/CVF Conference on Computer Vision and Pattern Recognition (CVPR)},
  year = {2026},
  url = {https://arxiv.org/abs/2512.14698}
}

@inproceedings{fan2026groundvts,
  title = {{GroundVTS}: Visual Token Sampling in Multimodal Large Language Models for Video Temporal Grounding},
  author = {Rong Fan and Kaiyan Xiao and Minghao Zhu and Liuyi Wang and Kai Dai and Zhao Yang},
  booktitle = {Proceedings of the IEEE/CVF Conference on Computer Vision and Pattern Recognition (CVPR)},
  year = {2026},
  url = {https://arxiv.org/abs/2604.02093}
}

@inproceedings{tang2025aks,
  title = {Adaptive Keyframe Sampling for Long Video Understanding},
  author = {Xi Tang and Jihao Qiu and Lingxi Xie and Yunjie Tian and Jianbin Jiao and Qixiang Ye},
  booktitle = {Proceedings of the IEEE/CVF Conference on Computer Vision and Pattern Recognition (CVPR)},
  year = {2025},
  doi = {10.1109/cvpr52734.2025.02711}
}

@inproceedings{zhang2025qframe,
  title = {{Q-Frame}: Query-aware Frame Selection and Multi-Resolution Adaptation for {Video-LLMs}},
  author = {Shaojie Zhang and Jiahui Yang and Jianqin Yin and Zhenbo Luo and Jian Luan},
  booktitle = {Proceedings of the IEEE/CVF International Conference on Computer Vision (ICCV)},
  year = {2025},
  url = {https://arxiv.org/abs/2506.22139}
}

@article{zanella2026codecselect,
  title = {{Codec-guided} Selection Cheaply Removes Redundant Frames for Video {LMMs}},
  author = {Luca Zanella and Muhammad Ferjad Naeem and Yongqin Xian and Elisa Ricci and Massimiliano Mancini and Federico Tombari and Alessio Tonioni},
  journal = {arXiv preprint arXiv:2611.36681},
  year = {2026},
  url = {https://arxiv.org/abs/2611.36681}
}

@inproceedings{jung2025consistency,
  title = {On the Consistency of Video Large Language Models in Temporal Comprehension},
  author = {Minjoon Jung and Junbin Xiao and Byoung-Tak Zhang and Angela Yao},
  booktitle = {Proceedings of the IEEE/CVF Conference on Computer Vision and Pattern Recognition (CVPR)},
  year = {2025},
  doi = {10.1109/cvpr52734.2025.01280}
}

@inproceedings{li2026timeblind,
  title = {{TimeBlind}: A Spatio-Temporal Compositionality Benchmark for Video {LLMs}},
  author = {Baiqi Li and Kangyi Zhao and Ce Zhang and Chancharik Mitra and {Jean de Dieu} Nyandwi and Gedas Bertasius},
  booktitle = {Proceedings of the 2026 Conference on Empirical Methods in Natural Language Processing (EMNLP)},
  year = {2026},
  url = {https://arxiv.org/abs/2602.00288}
}

@article{bhatia2026motionblind,
  title = {{MotionBlind}: Probing the Illusion of Motion Understanding in {Video-LLMs}},
  author = {Dhairya Bhatia and Bishoy Galoaa and Oliver Fritsche and Shahid Kamal and Muhammad Obaidullah Abdul Salam and Umer Saleem and Om Rastogi and Frania Felix Chettiar and Nesli Erdogmus and Sarah Ostadabbas},
  journal = {arXiv preprint arXiv:2609.09528},
  year = {2026},
  url = {https://arxiv.org/abs/2609.09528}
}

@inproceedings{shin2026beforeitfades,
  title = {Before It Fades: Reinforcing Temporal Representations at Inference Time in {VideoLLMs}},
  author = {Youngwoo Shin and Yusung Ro and Minseo Kim and Junmo Kim},
  booktitle = {Advances in Neural Information Processing Systems (NeurIPS)},
  year = {2026},
  url = {https://arxiv.org/abs/2610.01595}
}

@inproceedings{gao2017tall,
  title = {{TALL}: Temporal Activity Localization via Language Query},
  author = {Jiyang Gao and Chen Sun and Zhenheng Yang and Ram Nevatia},
  booktitle = {Proceedings of the IEEE International Conference on Computer Vision (ICCV)},
  year = {2017},
  doi = {10.1109/iccv.2017.563}
}

@inproceedings{krishna2017dense,
  title = {Dense-Captioning Events in Videos},
  author = {Ranjay Krishna and Kenji Hata and Frederic Ren and Li Fei-Fei and Juan Carlos Niebles},
  booktitle = {Proceedings of the IEEE International Conference on Computer Vision (ICCV)},
  year = {2017},
  doi = {10.1109/iccv.2017.83}
}

@inproceedings{lei2021qvhighlights,
  title = {{QVHighlights}: Detecting Moments and Highlights in Videos via Natural Language Queries},
  author = {Jie Lei and Tamara L. Berg and Mohit Bansal},
  booktitle = {Advances in Neural Information Processing Systems (NeurIPS)},
  year = {2021},
  url = {https://arxiv.org/abs/2107.09609}
}

@inproceedings{liu2024tempcompass,
  title = {{TempCompass}: Do Video {LLMs} Really Understand Videos?},
  author = {Yuanxin Liu and Shicheng Li and Yi Liu and Yuxiang Wang and Shuhuai Ren and Lei Li and Sishuo Chen and Xu Sun and Lu Hou},
  booktitle = {Findings of the Association for Computational Linguistics: ACL 2024},
  year = {2024},
  doi = {10.18653/v1/2024.findings-acl.517}
}

@inproceedings{liu2024mmbench,
  title = {{MMBench}: Is Your Multi-modal Model an All-around Player?},
  author = {Yuan Liu and Haodong Duan and Yuanhan Zhang and Bo Li and Songyang Zhang and Wangbo Zhao and Yike Yuan and Jiaqi Wang and Conghui He and Ziwei Liu and Kai Chen and Dahua Lin},
  booktitle = {Computer Vision -- ECCV 2024},
  year = {2024},
  doi = {10.1007/978-3-031-72658-3_13}
}

@article{shao2024deepseekmath,
  title = {{DeepSeekMath}: Pushing the Limits of Mathematical Reasoning in Open Language Models},
  author = {Zhihong Shao and Peiyi Wang and Qihao Zhu and Runxin Xu and Junxiao Song and Xiao Bi and Haowei Zhang and Mingchuan Zhang and Y. K. Li and Y. Wu and Daya Guo},
  journal = {arXiv preprint arXiv:2402.03300},
  year = {2024},
  url = {https://arxiv.org/abs/2402.03300}
}

@inproceedings{hu2022lora,
  title = {{LoRA}: Low-Rank Adaptation of Large Language Models},
  author = {Edward J. Hu and Yelong Shen and Phillip Wallis and Zeyuan Allen-Zhu and Yuanzhi Li and Shean Wang and Lu Wang and Weizhu Chen},
  booktitle = {International Conference on Learning Representations (ICLR)},
  year = {2022},
  url = {https://arxiv.org/abs/2106.09685}
}

@inproceedings{zhou2019mctaco,
  title = {{``Going on a vacation''} takes longer than {``Going for a walk''}: A Study of Temporal Commonsense Understanding},
  author = {Ben Zhou and Daniel Khashabi and Qiang Ning and Dan Roth},
  booktitle = {Proceedings of the 2019 Conference on Empirical Methods in Natural Language Processing and the 9th International Joint Conference on Natural Language Processing (EMNLP-IJCNLP)},
  year = {2019},
  doi = {10.18653/v1/D19-1332}
}

@inproceedings{kaushik2020counterfactual,
  title = {Learning the Difference that Makes a Difference with Counterfactually-Augmented Data},
  author = {Divyansh Kaushik and Eduard Hovy and Zachary C. Lipton},
  booktitle = {International Conference on Learning Representations (ICLR)},
  year = {2020},
  url = {https://arxiv.org/abs/1909.12434}
}

@inproceedings{benaim2020speednet,
  title = {{SpeedNet}: Learning the Speediness in Videos},
  author = {Sagie Benaim and Ariel Ephrat and Oran Lang and Inbar Mosseri and William T. Freeman and Michael Rubinstein and Michal Irani and Tali Dekel},
  booktitle = {Proceedings of the IEEE/CVF Conference on Computer Vision and Pattern Recognition (CVPR)},
  year = {2020},
  doi = {10.1109/cvpr42600.2020.00994}
}

@inproceedings{wallace2019numeracy,
  title = {Do {NLP} Models Know Numbers? {Probing} Numeracy in Embeddings},
  author = {Eric Wallace and Yizhong Wang and Sujian Li and Sameer Singh and Matt Gardner},
  booktitle = {Proceedings of the 2019 Conference on Empirical Methods in Natural Language Processing and the 9th International Joint Conference on Natural Language Processing (EMNLP-IJCNLP)},
  year = {2019},
  doi = {10.18653/v1/D19-1534}
}

@inproceedings{longpre2021entity,
  title = {Entity-Based Knowledge Conflicts in Question Answering},
  author = {Shayne Longpre and Kartik Perisetla and Anthony Chen and Nikhil Ramesh and Chris DuBois and Sameer Singh},
  booktitle = {Proceedings of the 2021 Conference on Empirical Methods in Natural Language Processing (EMNLP)},
  year = {2021},
  doi = {10.18653/v1/2021.emnlp-main.565}
}

@inproceedings{zhou2023contextfaithful,
  title = {Context-faithful Prompting for Large Language Models},
  author = {Wenxuan Zhou and Sheng Zhang and Hoifung Poon and Muhao Chen},
  booktitle = {Findings of the Association for Computational Linguistics: EMNLP 2023},
  year = {2023},
  doi = {10.18653/v1/2023.findings-emnlp.968}
}

@inproceedings{jain2019attention,
  title = {Attention is not Explanation},
  author = {Sarthak Jain and Byron C. Wallace},
  booktitle = {Proceedings of the 2019 Conference of the North American Chapter of the Association for Computational Linguistics: Human Language Technologies (NAACL-HLT)},
  year = {2019},
  doi = {10.18653/v1/N19-1357}
}

@article{sethuraman2026reveal,
  title = {Stress Tests {REVEAL} Fragile Temporal and Visual Grounding in Video-Language Models},
  author = {{Sethuraman}, T. V. and Savya Khosla and Aditi Tiwari and Vidya Ganesh and Rakshana Jayaprakash and Aditya Jain and Vignesh Srinivasakumar and Onkar Kishor Susladkar and Joey Wang and Srinidhi Sunkara and Aditya Shanmugham and Rakesh Vaideeswaran and Abbaas Alif Mohamed Nishar and Simon Jenni and Derek Hoiem},
  journal = {arXiv preprint arXiv:2602.11244},
  year = {2026},
  url = {https://arxiv.org/abs/2602.11244}
}

@inproceedings{jin2026outputtime,
  title = {How Should Video {LLMs} Output Time? {An} Analysis of Efficient Temporal Grounding Paradigms},
  author = {Shengji Jin and Yuanhao Zou and Victor Zhu and Zhengping Ji and Chen Chen},
  booktitle = {Proceedings of the IEEE/CVF Conference on Computer Vision and Pattern Recognition Workshops (CVPRW)},
  year = {2026},
  url = {https://arxiv.org/abs/2604.08966}
}

@inproceedings{stolfo2023arithmetic,
  title = {A Mechanistic Interpretation of Arithmetic Reasoning in Language Models using Causal Mediation Analysis},
  author = {Alessandro Stolfo and Yonatan Belinkov and Mrinmaya Sachan},
  booktitle = {Proceedings of the 2023 Conference on Empirical Methods in Natural Language Processing (EMNLP)},
  pages = {7035--7052},
  year = {2023},
  doi = {10.18653/v1/2023.emnlp-main.435}
}

@inproceedings{soucek2024transnetv2,
  title = {{TransNet V2}: An Effective Deep Network Architecture for Fast Shot Transition Detection},
  author = {Tom{\'a}{\v{s}} Sou{\v{c}}ek and Jakub Loko{\v{c}}},
  booktitle = {Proceedings of the 32nd ACM International Conference on Multimedia (ACM MM)},
  pages = {11218--11221},
  year = {2024},
  doi = {10.1145/3664647.3685517}
}

@inproceedings{wang2025timer1,
  title = {{Time-R1}: Post-Training Large Vision Language Model for Temporal Video Grounding},
  author = {Ye Wang and Ziheng Wang and Boshen Xu and Yang Du and Kejun Lin and Zihan Xiao and Zihao Yue and Jianzhong Ju and Liang Zhang and Dingyi Yang and Xiangnan Fang and Zewen He and Zhenbo Luo and Wenxuan Wang and Junqi Lin and Jian Luan and Qin Jin},
  booktitle = {Advances in Neural Information Processing Systems (NeurIPS)},
  year = {2025},
  url = {https://arxiv.org/abs/2503.13377}
}

@article{li2025videochatr1,
  title = {{VideoChat-R1}: Enhancing Spatio-Temporal Perception via Reinforcement Fine-Tuning},
  author = {Xinhao Li and Ziang Yan and Desen Meng and Lu Dong and Xiangyu Zeng and Yinan He and Yali Wang and Yu Qiao and Yi Wang and Limin Wang},
  journal = {arXiv preprint arXiv:2504.06958},
  year = {2025},
  url = {https://arxiv.org/abs/2504.06958}
}

@article{zou2026finishstrong,
  title = {{FinishStrong}: Learning to End Well after Imperfect Start in Video Temporal Grounding},
  author = {Yuda Zou and Boxiang Zhou and Xin Zhou and Yibo Chen and Dejia Song and Xu Tang and Yao Hu and Yongchao Xu},
  journal = {arXiv preprint arXiv:2611.01765},
  year = {2026},
  url = {https://arxiv.org/abs/2611.01765}
}

@article{du2026crpo,
  title = {Learning Spatiotemporal Sensitivity in Video {LLMs} via Counterfactual Reinforcement Learning},
  author = {Dazhao Du and Jian Liu and Jialong Qin and Tao Han and Bohai Gu and Fangqi Zhu and Yujia Zhang and Eric Liu and Xi Chen and Song Guo},
  journal = {arXiv preprint arXiv:2605.21988},
  year = {2026},
  url = {https://arxiv.org/abs/2605.21988}
}

@article{du2026knowwhen,
  title = {{MLLMs} Know When Before Speaking: Revealing and Recovering Temporal Grounding via Attention Cues},
  author = {Dazhao Du and Liao Duan and Jian Liu and Tao Han and Yujia Zhang and Eric Liu and Xi Chen and Song Guo},
  journal = {arXiv preprint arXiv:2605.21954},
  year = {2026},
  url = {https://arxiv.org/abs/2605.21954}
}

@inproceedings{wu2026seeingfast,
  title = {Seeing Fast and Slow: Learning the Flow of Time in Videos},
  author = {Yen-Siang Wu and Rundong Luo and Jingsen Zhu and Tao Tu and Ali Farhadi and Matthew Wallingford and Yu-Chiang Frank Wang and Steve Marschner and Wei-Chiu Ma},
  booktitle = {Computer Vision -- ECCV 2026},
  pages = {529--547},
  year = {2026},
  url = {https://arxiv.org/abs/2604.21931}
}

@inproceedings{tan2025decoupled,
  title = {Decoupled Proxy Alignment: Mitigating Language Prior Conflict for Multimodal Alignment in {MLLMs}},
  author = {Chenkun Tan and Pengyu Wang and Shaojun Zhou and Botian Jiang and Zhaowei Li and Dong Zhang and Xinghao Wang and Yaqian Zhou and Xipeng Qiu},
  booktitle = {Findings of the Association for Computational Linguistics: EMNLP 2025},
  pages = {20954--20970},
  year = {2025},
  url = {https://aclanthology.org/2025.findings-emnlp.1142/}
}

@inproceedings{wang2025unifiedvisual,
  title = {{UnifiedVisual}: A Framework for Constructing Unified Vision-Language Datasets},
  author = {Pengyu Wang and Shaojun Zhou and Chenkun Tan and Xinghao Wang and Wei Huang and Zhen Ye and Zhaowei Li and Botian Jiang and Dong Zhang and Xipeng Qiu},
  booktitle = {Proceedings of the 2025 Conference on Empirical Methods in Natural Language Processing (EMNLP)},
  pages = {30867--30899},
  year = {2025},
  url = {https://aclanthology.org/2025.emnlp-main.1572/}
}

@article{wang2026mossvideopreview,
  title = {{MOSS-Video-Preview}: Toward Real-Time Video Understanding via Cross-Attention},
  author = {Pengyu Wang and Chenkun Tan and Shaojun Zhou and Wei Huang and Qirui Zhou and Zhan Huang and Zhen Ye and Jijun Cheng and Xiaomeng Qian and Yanxin Chen and Xingyang He and Huazheng Zeng and Chenghao Wang and Pengfei Wang and Hongkai Wang and Shanqing Gao and Yixian Tian and Chenghao Liu and Xinghao Wang and Botian Jiang and Xipeng Qiu},
  journal = {arXiv preprint arXiv:2606.07639},
  year = {2026},
  url = {https://arxiv.org/abs/2606.07639}
}

@article{wang2026mossvl,
  title = {{MOSS-VL} Technical Report},
  author = {Pengyu Wang and Chenkun Tan and Shaojun Zhou and Qirui Zhou and Yanxin Chen and Xingyang He and Huazheng Zeng and Jijun Cheng and Chenghao Wang and Xiaomeng Qian and Pengfei Wang and Zhan Huang and Shanqing Gao and Wei Huang and Longjun Cao and Wu Ran and Jie Liu and Changtai Zhu and Hongkai Wang and Yixian Tian and Chenghao Liu and Zhen Ye and Xinghao Wang and Botian Jiang and Guoguo Feng and Zhaoye Fei and Ruixiao Li and Mingshu Chen and Yang Gao and Qinyuan Cheng and Shimin Li and Xipeng Qiu},
  journal = {arXiv preprint arXiv:2608.15045},
  year = {2026},
  url = {https://arxiv.org/abs/2608.15045}
}

\clearpage
\appendix
\raggedbottom
\makeatletter
\setlength{\@fptop}{0pt}
\setlength{\@fpsep}{10pt}
\setlength{\@fpbot}{0pt plus 1fil}
\setlength{\@dblfptop}{0pt}
\setlength{\@dblfpsep}{10pt}
\setlength{\@dblfpbot}{0pt plus 1fil}
\makeatother

\section{Implementation Details and Prompts}
\label{app:impl}

\paragraph{Data Provenance, Overlap Filtering, and Control Construction.}
Our $400$ counterfactual source clips ($11.0\text{--}44.0\text{s}$ base duration) comprise $200$ public YouTube shots (segmented with TransNetV2, \citealp{soucek2024transnetv2}, and annotated by Gemini~3.8~Flash, \citealp{google2026gemini38flash}) and $200$ open-source training clips ($160$ Charades-STA train, \citealp{gao2017tall}; $40$ ActivityNet train, \citealp{krishna2017dense}). For the $200$ background-spliced triples, unrelated dynamic clips from the training pool are concatenated before and after each speed-scaled clip via FFmpeg to match $T_{\text{fixed}} = \lceil 2 T_i + 6 \rceil\,\text{s}$ across $k \in \{0.5, 1.0, 2.0\}$ with random front offset $L_{\text{pre}} \ge 2\text{s}$ and zero static freeze frames. Our \textbf{$1\times$ Matched} control uses $1{,}200$ distinct original-speed ($k{=}1.0$) clips ($600$ web, $545$ Charades train, $55$ ActivityNet train---a slight $+5.4$\,pt Charades-train tilt favoring Control on Charades) across the identical five temporal tasks ($6{,}000$ rows, zero speed scaling or splicing) plus the identical $8{,}400$ general replay rows ($7{,}200$ English video QA/captioning rows and $1{,}200$ English image-captioning rows $\le 1.8\text{M}$\,px). Our \textbf{$1\times$ Spliced} control takes the exact same $1{,}200$ original-speed clips and $8{,}400$ replay rows, keeping $600$ clips ($300$ web, $300$ open-source) unspliced and dynamically background-splicing the other $600$ clips at $k{=}1.0$ using the exact same $T_{\text{fixed}}$ and $L_{\text{pre}}$ splice procedure (zero speed scaling). For Fixed-Length Stream evaluation ($T{=}75\text{s}$, $n{=}200$), distractor backgrounds are drawn strictly from other held-out Charades-STA test clips, $100\%$ disjoint from the $400$-clip training splice pool. Automated video-ID and regex filtering verifies strictly zero overlap against Charades-STA test, Charades-CD \texttt{test\_ood}, CharadesTimeLens test, ActivityNet val, QVHighlights val, \textsc{TempCompass}, and \textsc{MMBench}. In Table~\ref{tab:ablation_500}, $100\%$ Background-Spliced combines $200$ spliced counterfactual triples ($3{,}000$ rows) with $600$ spliced $1\times$ clips ($3{,}000$ rows) and $8{,}400$ replay rows, while Direct-Only and Web-Only use static-frame padding on their fixed-length half.

\paragraph{Hyperparameters and Compute.}
All five budget-matched models train for $1$ epoch ($450$ steps, global batch size $32$, cosine decay with ${\sim}9\text{--}10\%$ warmup, BF16, FlashAttention-2 for Qwen models and SDPA for GLM-4.6V-Flash and Gemma-4, $2.0$\,fps sampling, $4\text{--}192$ frames, seed $42$) on $8{\times}\text{H200}$ GPUs ($40\text{--}150$\,min per model). The additive \textbf{Ours (Additive, 18.4K)} pool on Qwen3.5-9B unites the full $1\times$ Spliced pool ($600$ unspliced + $600$ spliced $1.0\times$ clips, $6{,}000$ rows) with the $400$ counterfactual clips ($4{,}000$ $k{\in}\{0.5,2.0\}$ rows) plus the identical $8{,}400$ replay rows ($18{,}400$ rows total, $575$ steps, same optimizer and schedule). Qwen3.5-9B and Qwen2.5-VL-7B use full-parameter SFT (DeepSpeed ZeRO-3, $\text{lr}{=}2{\times}10^{-6}$); GLM-4.6V-Flash (ZeRO-2), Gemma-4-26B-A4B (ZeRO-3), and Qwen3.8-27B (ZeRO-3) use LoRA ($r{=}32, \alpha_{\text{LoRA}}{=}64$, all linear layers, $\text{lr}{=}5{\times}10^{-5}$). For the pure-text timeline control (\S\ref{sec:mechanism}), each video is rendered as a $1$\,fps text sequence \texttt{<t.t seconds> \{desc\}} (with \texttt{desc} set to \texttt{Event A} or the Charades caption inside $[k t_s, k t_e]$ and \texttt{Background} outside) queried with the Table~\ref{tab:prompts} Q1/Q2/Q3 templates. All evaluations use greedy decoding ($\text{temperature}{=}0$, \texttt{enable\_thinking=False} across Qwen, GLM-4.6V, and Gemma-4), seed-$42$ subset sampling, and the unified Table~\ref{tab:prompts} prompts (plus Time-R1-7B's official \texttt{<think>...</think><answer>} template in \S\ref{sec:phenom_results}). All decoded frames are passed to every model, including Gemma-4 (${\sim}31$ frames at $1$\,fps, ${\sim}61$ at $2$\,fps, $76$ on fixed-length streams); prompting Base Gemma-4 to output native \texttt{mm:ss} spans on $1$\,fps Charades-STA yields $97.5\%$ parse rate, $0.596$ Q3$_{\text{dur}}$ $E_t$, and $20.7\%$ 3-speed R@0.5 (vs.\ $0.653$ / $17.5\%$ with decimal seconds), confirming output format is not the bottleneck. Table~\ref{tab:prompts} lists the verbatim prompt templates.

\begin{table*}[t]
\centering
\scriptsize
\renewcommand{\arraystretch}{1.0}
\setlength{\tabcolsep}{3.0pt}
\begin{tabular}{l>{\raggedright\arraybackslash}p{12.2cm}}
\toprule
Query / Mode & Verbatim Template (\texttt{\{c\}} = event caption) \\
\midrule
Q1 (Direct) & \texttt{How many seconds long is the entire video? Answer with only a single number in seconds (e.g., 28.5).} \\
Q2 (Direct) & \texttt{How many seconds does the following event last in the video: "\{c\}"? Answer with only a single number in seconds (e.g., 6.5).} \\
Q2 (Boundary Arith.) & \texttt{How many seconds does the following event last in the video: "\{c\}"? First identify its start and end timestamps, then subtract to get the duration.} \\
Q3 (Direct) & \texttt{During what time interval (in seconds) does the following event happen in the video: "\{c\}"? Answer with only the start and end time in seconds formatted as "start - end" (e.g., 12.0 - 18.5).} \\
Q3 (End-First) & \texttt{For the event "\{c\}", state the exact end timestamp first, then the start timestamp, then the interval.} \\
Q3 (Start-First) & \texttt{For the event "\{c\}", state the exact start timestamp first, then the end timestamp, then the interval.} \\
Format-Template & Appends \texttt{Follow this exact output format: Start: 4.0s, End: 10.5s, Duration: 10.5 - 4.0 = 6.5 seconds.} (Q2) or \texttt{End: 18.5s, Start: 12.0s, Span: 12.0 to 18.5s.} (Q3). \\
Paraphrase 1 & (Q2) \texttt{For how long is "\{c\}" visible in the clip? Give a single number in seconds.} (Q3) \texttt{Locate the segment showing "\{c\}". Output only start and end times in seconds, e.g., 2.5 - 8.0.} \\
Paraphrase 2 & (Q2) \texttt{What is the elapsed time (in seconds) of the action "\{c\}"? Reply with a single number.} (Q3) \texttt{Identify when "\{c\}" starts and finishes (in seconds, format: start - end).} \\
Paraphrase 3 & (Q2) \texttt{Find the finish time and onset time of "\{c\}", then compute their difference in seconds.} (Q3) \texttt{Determine the ending moment and beginning moment of "\{c\}" in seconds (format: End: X, Start: Y, Span: Y - X).} \\
\bottomrule
\end{tabular}
\caption{Verbatim prompt templates used across main evaluations, explicit boundary-arithmetic decoding, format-template baselines, and paraphrase tests.}
\label{tab:prompts}
\end{table*}

\section{Supplementary Diagnostics}
\label{app:diag_tables}

\paragraph{Visual overlays, wide-FPS scan, mean ablation, and skip-count audit.}
Table~\ref{tab:overlay} shows that burning OCR timestamps onto frames leaves Qwen3.5-9B Q3$_{\text{dur}}$ $E_t$ at $0.48\text{--}0.51$, and Table~\ref{tab:widefps} confirms $|E_f| \le 0.071$ across $0.25\text{--}2.0$\,fps. As a supplementary check to selective timestamp-token substitution (Table~\ref{tab:actpatch}, same $n{=}200, 1$\,fps subset), replacing all \texttt{<t seconds>} embeddings at layer 0 with their per-sample mean collapses Base Q2's $k{=}2$ mean from $13.4{\to}5.96\text{s}$ ($k{=}2/k{=}1$ ratio $1.70{\times}{\to}1.03{\times}$, Q3 mIoU $42.0{\to}9.5$) and inflates Ours Boundary Arithmetic $k{=}2$ Q2 MAE by $+162\%$ ($4.70{\to}12.34\text{s}$, Q3 mIoU $56.0{\to}4.5$), whereas replacing an equal count of visual tokens (${\sim}2\%$) shifts outputs by $\le 6\%$. Table~\ref{tab:piecewise} reports piecewise elasticities $E_t^{(0.5\to 1)}$ and $E_t^{(1\to 2)}$ across models. Across Table~\ref{tab:phenomenon}, Base Gemma-4-26B incurs $74/3{,}600$ parse failures, all on Q3 ($16/12/18$ at $1$\,fps, $11/9/8$ at $2$\,fps across $k{=}0.5/1/2$, scored as $0.0$ under strict full-$n$ scoring; LoRA SFT reduces this to $1$ failure, $0$ in Direct mode), LLaVA-OV-7B and GLM-4.6V-Flash incur $2/3{,}600$ each, and all other six models incur $0$ (leaving effective Q3$_{\text{dur}}$ $n{=}186/191$ on Gemma-4 and $200/199$ on LLaVA). Sample-level non-positive exclusions ($<2$ speeds with $y > 10^{-6}$) at $1/2$\,fps are $0/0$ for Q3$_{\text{dur}}$ across all nine models (GLM has $4$ zero records at $1$\,fps without dropping any sample); for scalar Q2, sample-level exclusions are $0/0$ (2B), $3/3$ (9B), $2/1$ (27B), $25/17$ (Qwen3-VL), $7/1$ (Qwen2.5-VL), $7/3$ (Time-R1), $1/1$ (LLaVA-OV, GLM-4.6V), and $30/27$ (Gemma-4). Imputing every zero at $0.1\text{s}$ shifts Q3$_{\text{dur}}$ $E_t$ by $0.000$ on $8/9$ models ($+0.027$ on GLM $1$\,fps) and Q2 $E_t$ by $\le 0.02$ on five models ($\le 0.06$ across all nine).

\begin{table*}[t]
\centering
\scriptsize
\renewcommand{\arraystretch}{0.88}
\setlength{\tabcolsep}{3.8pt}
\begin{tabular}{lcccccc}
\toprule
Visual Timestamp Overlay (Qwen3.5-9B, $n{=}50$) & Q1 $E_t$ & Q2 $E_t$ & Q3$_{\text{dur}}$ $E_t$ & Q3$_{\text{mid}}$ $E_t$ & $k{=}1$ mIoU & $k{=}2$ R@0.5 \\
\midrule
Pixel Overlay (\texttt{t.ts} top-left, $1.0$\,fps) & 1.003 & 0.773 & 0.484 & 0.906 & 54.5 & 40.0 \\
Pixel Overlay (\texttt{t.ts} top-left, $2.0$\,fps) & 0.999 & 0.597 & 0.513 & 0.900 & 54.0 & 48.0 \\
\bottomrule
\end{tabular}
\caption{Pixel-level visual timestamp overlay check on Qwen3.5-9B ($n{=}50$). Explicit OCR timestamps rendered on every frame fail to lift Q3$_{\text{dur}}$ $E_t$ above $0.48\text{--}0.51$.}
\label{tab:overlay}
\end{table*}

\begin{table*}[t]
\centering
\scriptsize
\renewcommand{\arraystretch}{0.88}
\setlength{\tabcolsep}{3.6pt}
\begin{tabular}{lccccc}
\toprule
Rate ($k{=}1$, Qwen3.5-9B, $n{=}50$) & Q1 MAE$\downarrow$ & Q2 MAE$\downarrow$ & Q3 mIoU & Q3 R@0.5 & Overall $E_f$ [95\% CI] \\
\midrule
$0.25$\,fps & 2.12s & 5.42s & 41.7 & 46.0 & Q1: $+0.034$ [$+0.026, +0.043$] \\
$0.50$\,fps & 1.22s & 6.11s & 51.3 & 60.0 & Q2: $-0.071$ [$-0.209, +0.073$] \\
$1.00$\,fps & 0.45s & 4.92s & 53.4 & 66.0 & Q3$_{\text{dur}}$: $-0.029$ [$-0.083, +0.019$] \\
$2.00$\,fps & 0.29s & 4.66s & 53.9 & 66.0 & Q3$_{\text{mid}}$: $+0.038$ [$-0.023, +0.098$] \\
\bottomrule
\end{tabular}
\caption{Wide frame-rate scan ($0.25\text{--}2.0$\,fps, $8\times$ token range, $n{=}50$ random subset) confirming near-zero uniform-grid frame leakage on Qwen3.5-9B.}
\label{tab:widefps}
\end{table*}

\begin{table*}[t]
\centering
\scriptsize
\renewcommand{\arraystretch}{0.86}
\setlength{\tabcolsep}{3.0pt}
\begin{tabular}{lcccccc}
\toprule
Piecewise Elasticity ($1$\,fps) & Q3$_{\text{dur}}$ $E_t$ & $E_t^{(0.5\to 1)}$ & $E_t^{(1\to 2)}$ & Q2 $E_t$ & Q2 $E_t^{(0.5\to 1)}$ & Q2 $E_t^{(1\to 2)}$ \\
\midrule
Qwen3.5-9B (Base, trimmed $n{=}500$) & 0.447 & 0.461 & 0.434 & 0.710 & 0.619 & 0.800 \\
Qwen3.8-27B (Base, trimmed $n{=}200$) & 0.531 & 0.463 & 0.599 & 0.644 & 0.598 & 0.691 \\
Qwen2.5-VL-7B (Base, MRoPE $n{=}200$) & 0.244 & 0.283 & 0.206 & 0.322 & 0.796 & $-$0.152 \\
Time-R1-7B (Base, RLVR $n{=}200$) & 0.365 & 0.365 & 0.364 & 0.765 & 1.081 & 0.449 \\
GLM-4.6V-Flash (Base, trimmed $n{=}200$) & 0.840 & 0.740 & 0.939 & 0.776 & 0.798 & 0.753 \\
Gemma-4-26B (Base, trimmed $n{=}200$) & 0.669 & 0.627 & 0.711 & 0.518 & 0.436 & 0.599 \\
\midrule
9B $1\times$ Spliced (trimmed / fixed-75s) & 0.502 / 0.287 & 0.454 / 0.250 & 0.551 / 0.323 & 0.493 / 0.229 & 0.473 / 0.187 & 0.512 / 0.271 \\
9B \textbf{Ours ($14.4\text{K}$)} (trimmed / fixed-75s) & \textbf{0.777 / 0.468} & \textbf{0.730 / 0.460} & \textbf{0.824 / 0.477} & \textbf{0.765 / 0.450} & \textbf{0.748 / 0.430} & \textbf{0.782 / 0.469} \\
\bottomrule
\end{tabular}
\caption{Piecewise elasticity decomposition (strict 3-point positive subset; $0.001\text{--}0.016$ shifts vs.\ Tables~\ref{tab:main_train}--\ref{tab:ablation_500} reflect requiring all 3 speeds positive) into speed-up ($E_t^{(0.5\to 1)}$) and slow-down ($E_t^{(1\to 2)}$) slopes at $1$\,fps. Q3$_{\text{dur}}$ is symmetric across both halves, whereas scalar Q2 is asymmetric on MRoPE models. \textbf{Bold} compares the bottom two 9B SFT rows: Ours improves both halves symmetrically.}
\label{tab:piecewise}
\end{table*}

\section{Extended Generalization Results}
\label{app:extended}

Tables~\ref{tab:real_slowmo}--\ref{tab:ext_gen} report re-decoded $2\times$ slow-motion ($n{=}50$), bit-identical fixed-length streams ($I(T_{\text{total}};k){=}0$, $I(N_{\text{event}};k){=}0$, $n{=}200$), non-uniform adaptive keyframe and local frame-density tests ($n{=}200$), clean-boundary CharadesTimeLens ($n{=}500$), unseen speeds ($k{\in}\{0.33, 1.5, 3.0\}$, $n{=}200$), three unseen paraphrases, ActivityNet ($n{=}100$, $36\text{--}237\text{s}$), and held-out $120\text{--}150\text{s}$ ActivityNet/QVHighlights splits ($n{=}300$, disjoint from training).

\begin{table*}[t]
\centering
\scriptsize
\renewcommand{\arraystretch}{0.88}
\setlength{\tabcolsep}{4.0pt}
\begin{tabular}{lcccc}
\toprule
Re-Decoded $2\times$ Slow-Motion ($n{=}50$, Qwen3.5-9B) & \makecell{Q2 MAE$\downarrow$\\(1/2fps, s)} & \makecell{Q3 mIoU\\(1/2fps)} & \makecell{Q3 R@0.5\\(1/2fps)} & \makecell{Q3 R@0.3\\(1/2fps)} \\
\midrule
Qwen3.5-9B (Base) & 10.32 / 10.03 & 44.9 / 44.0 & 52.0 / 48.0 & 76.0 / 74.0 \\
Qwen3.5-9B ($1\times$ Matched) & 5.41 / 5.84 & 58.9 / 55.2 & 72.0 / 68.0 & \textbf{90.0} / 88.0 \\
Qwen3.5-9B (Ours, $14.4\text{K}$) & 5.51 / 6.05 & 56.2 / 56.7 & 68.0 / 70.0 & 86.0 / 90.0 \\
Qwen3.5-9B (Ours, Additive $18.4\text{K}$) & \textbf{5.21 / 5.08} & \textbf{60.8 / 60.3} & \textbf{76.0 / 74.0} & \textbf{90.0 / 92.0} \\
\bottomrule
\end{tabular}
\caption{Re-decoded $2\times$ slow-motion with distinct frames ($n{=}50$; Base Qwen3.8-27B gets $8.73/9.21\text{s}$ MAE and $51.3/48.7$ mIoU). Adding counterfactual triples to the full $1.0\times$ pool matches or outperforms all baselines across all eight metrics ($7/8$ strict wins, $1$ tie at $1$\,fps R@0.3).}
\label{tab:real_slowmo}
\end{table*}

\begin{table*}[t]
\centering
\scriptsize
\renewcommand{\arraystretch}{0.86}
\setlength{\tabcolsep}{3.0pt}
\begin{tabular}{lccccc}
\toprule
Bit-Identical Fixed-Length ($T{=}75\text{s}, n{=}200$) & Q2 $E_t$ & Q3$_{\text{dur}}$ $E_t$ & Q2 MAE$\downarrow$ ($k{=}1$/$2$, s) & mIoU ($k{=}0.5/1/2$) & R@0.5 ($k{=}0.5/1/2$, Mean) \\
\midrule
Qwen3.5-9B (Base) & 0.390 & 0.298 & 5.69 / 10.45 & 49.9 / 49.1 / 37.4 & 53.5 / 56.5 / 32.5 (47.5) \\
Qwen3.5-9B ($1\times$ Spliced) & 0.330 & 0.393 & \textbf{2.50} / 5.83 & 50.7 / 57.7 / 51.5 & 52.5 / 70.0 / 60.5 (61.0) \\
Qwen3.5-9B (Ours, 50/50, $14.4\text{K}$) & 0.558 & 0.583 & 3.55 / 5.33 & 53.2 / 57.8 / 52.5 & 60.5 / 69.5 / 64.5 (64.8) \\
Qwen3.5-9B (Ours, $100\%$ Spliced, $14.4\text{K}$) & 0.509 & 0.539 & 2.79 / \textbf{5.20} & 53.3 / \textbf{58.5} / 54.5 & 59.5 / \textbf{72.5} / 68.0 (\textbf{66.7}) \\
Qwen3.5-9B (Ours, Additive $18.4\text{K}$) & \textbf{0.569} & \textbf{0.614} & 3.16 / 5.37 & \textbf{53.6} / 56.9 / \textbf{54.9} & \textbf{61.5} / 68.5 / \textbf{69.0} (66.3) \\
\bottomrule
\end{tabular}
\caption{Bit-Identical Fixed-Length Streams ($1$\,fps, $n{=}200$): holding both total stream duration ($75\text{s}$) and the exact event frame sequence bit-identical across $k{\in}\{0.5,1,2\}$ eliminates both total-length and event-frame-count shortcuts. All three Counterfactual SFT variants beat $1\times$ Spliced significantly in Q3$_{\text{dur}}$ $E_t$ ($p{<}0.0001$) and Mean R@0.5 ($p{=}0.032 / 0.0002 / 0.001$).}
\label{tab:bitid_full}
\end{table*}

\begin{table*}[t]
\centering
\scriptsize
\renewcommand{\arraystretch}{0.86}
\setlength{\tabcolsep}{2.6pt}
\begin{tabular}{lcccccc}
\toprule
Non-Uniform Sampling (Qwen3.5-9B, $n{=}200$) & \makecell{Local $4\times$ $E_f$\\(Q2 / Q3$_{\text{dur}}$)} & \makecell{Dense/Sparse\\mIoU ($k{=}1$)} & \makecell{Motion-KF\\Q1 / Q2 $E_t$} & \makecell{Motion-KF\\Q3$_{\text{dur}}$ $E_t$} & \makecell{Motion-KF $k{=}2$\\Q2 MAE$\downarrow$ / mIoU} & \makecell{Motion-KF R@0.5\\$k{=}0.5/1/2$ (Mean)} \\
\midrule
Qwen3.5-9B (Base) & +0.147 / +0.009 & 53.8 / 49.9 & 0.997 / 0.486 & 0.409 & 10.03s / 40.0 & 63.5 / 57.5 / 39.0 (53.3) \\
Qwen3.5-9B ($1\times$ Spliced) & \textbf{$-$0.006 / $-$0.003} & \textbf{64.0 / 53.9} & 0.995 / 0.450 & 0.441 & 6.00s / 47.5 & 58.0 / \textbf{67.5} / 58.0 (61.2) \\
Qwen3.5-9B (\textbf{Ours}, $14.4\text{K}$) & $-$0.017 / $-$0.022 & 60.2 / 53.5 & 0.994 / \textbf{0.771} & \textbf{0.773} & \textbf{5.09s / 51.5} & \textbf{67.5} / 65.5 / \textbf{60.5} (\textbf{64.5}) \\
\bottomrule
\end{tabular}
\caption{Non-uniform adaptive keyframe and local frame-density evaluation ($n{=}200$, exact physical timestamps via \texttt{VideoMetadata}). Left: $4\times$ local event frame-density shift ($2.0/0.5$ vs.\ $0.5/2.0$\,fps inside/outside $[t_s,t_e]$ at $k{=}1.0$). Right: motion-based non-uniform keyframe selection (same frame budget as $1$\,fps uniform). Ours eliminates Base's $+0.147$ Q2 density bias and lifts non-uniform keyframe Q3$_{\text{dur}}$ $E_t$ ($p{<}0.0001$ vs.\ $1\times$ Spliced) and 3-speed R@0.5 ($+11.2$\,pt vs.\ Base, $+3.3$\,pt vs.\ $1\times$ Spliced).}
\label{tab:nonuniform}
\end{table*}

\begin{table*}[t]
\centering
\scriptsize
\renewcommand{\arraystretch}{0.86}
\setlength{\tabcolsep}{3.0pt}
\begin{tabular}{lcccccc}
\toprule
CharadesTimeLens ($n{=}500$; \citealp{zhang2026timelens}) & Q2 $E_t$ (1/2) & Q3$_{\text{dur}}$ $E_t$ (1/2) & Q2 MAE$\downarrow$ ($k{=}1$/$2$, s) & $k{=}1$/$2$ mIoU & $k{=}1$/$2$ R@0.5 & Fail \\
\midrule
Qwen3.5-9B (Base) & \textbf{0.821} / 0.473 & 0.501 / 0.522 & 4.52 / 8.55 & \textbf{45.7} / 44.7 & 47.6 / 45.8 & 0 \\
Qwen3.5-9B ($1\times$ Matched; $545$ Charades clips) & 0.536 / 0.520 & 0.539 / 0.528 & 4.58 / 6.50 & 40.0 / 42.7 & 36.6 / 41.8 & 0 \\
Qwen3.5-9B (Ours; $160$ Charades clips) & 0.732 / \textbf{0.741} & \textbf{0.757 / 0.766} & 4.27 / 6.89 & 42.4 / 43.0 & 44.6 / 42.2 & 0 \\
Qwen3.5-9B (Web-Only; $0$ Charades clips) & 0.691 / 0.661 & 0.750 / 0.691 & \textbf{2.73 / 4.97} & 45.3 / \textbf{44.9} & \textbf{51.0 / 49.0} & 0 \\
\bottomrule
\end{tabular}
\caption{Clean human-reannotated CharadesTimeLens ($n{=}500$, $1$\,fps mIoU/R@0.5). Pure Web-Only counterfactual training transfers zero-shot ($51.0\%$ R@0.5, $45.3$ mIoU vs.\ Base $47.6\% / 45.7$), while adding looser Charades-STA training clips shifts span style accordingly ($0 \to 160 \to 545$ clips: $45.3 \to 42.4 \to 40.0$ mIoU).}
\label{tab:chartl_full}
\end{table*}

\begin{table*}[t]
\centering
\scriptsize
\renewcommand{\arraystretch}{0.88}
\setlength{\tabcolsep}{1.8pt}
\begin{tabular}{lcccccc}
\toprule
Qwen3.5-9B Extended Generalization ($1$\,fps) & Q2 $E_t$ & Q3$_{\text{dur}}$ $E_t$ & Q2 MAE$\downarrow$ (s) & \multicolumn{3}{c}{Grounding R@0.5 (\%) / mIoU Breakdown} \\
\midrule
Unseen Speeds ($n{=}200$, $k{\in}\{0.33, 1.5, 3\}$): Base & 0.590 & 0.465 & 16.4 ($k{=}3$) & $k{=}0.33$: 54.5\% & $k{=}1.5$: 50.0\% & $k{=}3$: 28.5\% \\
Unseen Speeds: $1\times$ Matched & 0.530 & 0.542 & 9.04 ($k{=}3$) & $k{=}0.33$: 48.0\% & $k{=}1.5$: \textbf{70.5\%} & $k{=}3$: 57.0\% \\
Unseen Speeds: $1\times$ Spliced & 0.495 & 0.524 & 10.4 ($k{=}3$) & $k{=}0.33$: 51.5\% & $k{=}1.5$: 66.5\% & $k{=}3$: 50.5\% \\
Unseen Speeds: \textbf{Ours ($14.4\text{K}$)} & \textbf{0.810} & 0.799 & \textbf{7.62} ($k{=}3$) & $k{=}0.33$: \textbf{72.0\%} & $k{=}1.5$: 69.5\% & $k{=}3$: 65.0\% \\
Unseen Speeds: \textbf{Ours (Additive $18.4\text{K}$)} & 0.800 & \textbf{0.802} & 7.77 ($k{=}3$) & $k{=}0.33$: 70.5\% & $k{=}1.5$: 69.5\% & $k{=}3$: \textbf{68.5\%} \\
\midrule
Paraphrases ($n{=}200$, 3-template): Base & \textbf{0.857} & 0.481 & 6.80 / 14.0 ($k{=}1/2$) & $k{=}1$ mIoU: 52.5 & \multicolumn{2}{c}{$k{=}2$ R@0.5: 41.0\%} \\
Paraphrases ($n{=}200$, 3-template): \textbf{Ours} & 0.763 & \textbf{0.723} & \textbf{3.91 / 7.01} ($k{=}1/2$) & $k{=}1$ mIoU: \textbf{59.2} & \multicolumn{2}{c}{$k{=}2$ R@0.5: \textbf{69.2\%}} \\
\midrule
ActivityNet ($n{=}100, 36\text{--}237\text{s}$): Base & 0.486 & 0.545 & 38.4 ($k{=}2$) & $k{=}1$ mIoU: 45.5 & \multicolumn{2}{c}{$k{=}2$ R@0.5: 46.0\%} \\
ActivityNet ($n{=}100, 36\text{--}237\text{s}$): \textbf{Ours} & \textbf{0.717} & \textbf{0.793} & \textbf{34.9} ($k{=}2$) & $k{=}1$ mIoU: \textbf{46.4} & \multicolumn{2}{c}{$k{=}2$ R@0.5: \textbf{54.0\%}} \\
\midrule
\multicolumn{7}{l}{\textbf{Medium-to-Long Video} ($n{=}300$, $120\text{--}150\text{s}$ at $k{=}1$, $240\text{--}300\text{s}$ at $k{=}2$, max $64$ frames; Q3 width MAE; Base / $1\times$ Matched / Ours)} \\
ActivityNet ($n{=}300, k{=}1$) & \multicolumn{2}{c}{MAE: \textbf{9.4} / 11.9 / 11.5s} & \multicolumn{2}{c}{mIoU: 41.3 / 40.5 / \textbf{41.6}} & \multicolumn{2}{c}{R@0.5: 42.0 / 44.3 / \textbf{46.0\%}} \\
ActivityNet ($n{=}300, k{=}2$) & \multicolumn{2}{c}{MAE: \textbf{20.4} / 21.3 / 20.7s} & \multicolumn{2}{c}{mIoU: 36.6 / 38.8 / \textbf{40.4}} & \multicolumn{2}{c}{R@0.5: 37.7 / 43.3 / \textbf{46.3\%}} \\
QVHighlights ($n{=}300, k{=}1$) & \multicolumn{2}{c}{MAE: \textbf{10.6} / 12.9 / 12.5s} & \multicolumn{2}{c}{mIoU: \textbf{56.5} / 55.2 / 53.6} & \multicolumn{2}{c}{R@0.5: \textbf{59.7} / 59.3 / 56.7\%} \\
QVHighlights ($n{=}300, k{=}2$) & \multicolumn{2}{c}{MAE: 28.8 / 26.7 / \textbf{25.7s}} & \multicolumn{2}{c}{mIoU: 47.9 / 50.9 / \textbf{51.6}} & \multicolumn{2}{c}{R@0.5: 49.3 / 56.7 / \textbf{57.0\%}} \\
\bottomrule
\end{tabular}
\caption{Extended generalization on Qwen3.5-9B: unseen speeds (strict full-$n$ R@0.5; at $k{=}0.33$ Ours cuts Q2 MAE from $2.28 / 2.02\text{s}$ for $1\times$ Matched/Spliced to $1.06\text{s}$ and gains $+24.0 / {+}20.5$\,pt R@0.5), three unseen prompt paraphrases, ActivityNet ($n{=}100$, mean $145.3\text{s}$), and held-out $120\text{--}150\text{s}$ ActivityNet/QVHighlights \citep{lei2021qvhighlights} splits ($n{=}300$, disjoint from training; Base uses Direct decoding, while Boundary-Arithmetic Base reaches $41.6/46.3\%$ on ActivityNet $k{=}1$, $38.4/40.0\%$ at $k{=}2$, and $50.3/54.0\%$ on QVHighlights $k{=}2$).}
\label{tab:ext_gen}
\end{table*}

\section{Attention Probe, Direct Decoding, and Benchmark Breakdown}
\label{app:attn_probe}

\paragraph{Attention decay, Direct decoding, and \textsc{TempCompass} dimensions.}
Eager-attention weights onto \texttt{<t seconds>} spans on Base Qwen3.5-9B ($n{=}50, k{=}2.0$; Table~\ref{tab:attn_probe_full}) drop from the 1st to 2nd generated boundary in both orders ($0.257{\to}0.203$ Start-First; $0.238{\to}0.173$ End-First vs.\ $0.353$ decoupled; correlational evidence per \citealp{jain2019attention}). Table~\ref{tab:direct_full} reports zero-overhead Direct decoding for the remaining four models in Table~\ref{tab:main_train}: on GLM-4.6V, Gemma-4, and Qwen3.8-27B, Direct decoding achieves lower Q2 MAE than Boundary Arithmetic (with higher Q2 elasticity at $1$\,fps on Gemma-4/27B and $2$\,fps on GLM-4.6V), indicating that arithmetic supervision during training transfers effectively to zero-overhead inference. Table~\ref{tab:tc_dims} gives the five-dimension \textsc{TempCompass} breakdown: Order improves across all five models, Action remains within $\pm 0.5$\,pt across all five, GLM Direction dips $-3.3$\,pt, and Speed dips mildly (${\sim}1.9$\,pt) on 9B, GLM-4.6V, and Gemma-4---a modest trade-off from training on speed-scaled videos without explicit playback-speed disambiguation. On Qwen3.8-27B \textsc{MMBench} ($+4.6$\,pt, Table~\ref{tab:cross_bench}), inspection indicates our English replay reduces verbose formatting errors present in the base checkpoint.

\begin{table*}[t]
\centering
\scriptsize
\setlength{\tabcolsep}{4.0pt}
\begin{tabular}{lccccc}
\toprule
Layer Scope (Base Qwen3.5-9B, $n{=}50, k{=}2.0$) & \makecell{Start-First\\1st ($t_s$)} & \makecell{Start-First\\2nd ($t_e$)} & \makecell{End-First\\1st ($t_e$)} & \makecell{End-First\\2nd ($t_s$)} & \makecell{Decoupled\\($t_e$)} \\
\midrule
Late Layers (Second Half) & 0.257 & 0.203 & 0.238 & 0.173 & \textbf{0.353} \\
All Layers (Full Network) & 0.261 & 0.233 & 0.219 & 0.159 & \textbf{0.338} \\
\bottomrule
\end{tabular}
\caption{Attention mass onto \texttt{<t seconds>} tokens during generation of the 1st vs.\ 2nd boundary ($n{=}50, k{=}2.0$).}
\label{tab:attn_probe_full}
\end{table*}

\begin{table*}[t]
\centering
\scriptsize
\setlength{\tabcolsep}{2.4pt}
\begin{tabular}{lccccccc}
\toprule
Zero-Overhead Direct Mode ($n{=}200$) & Q2 $E_t$ (1/2) & Q3$_{\text{dur}}$ $E_t$ (1/2) & Q2 MAE$\downarrow$ ($k{=}1$/$2$, s) & $E_f$ (Q3$_{\text{dur}}$) & $k{=}1$ mIoU (1/2) & $k{=}2$ R@0.5 (1/2) & Fail \\
\midrule
GLM-4.6V-Flash (Ours Direct) & 0.899 / 0.909 & 0.876 / 0.792 & 3.08 / 5.83 & $-$0.302 & 51.1 / 50.7 & 53.0 / 52.5 & 0 \\
Gemma-4-26B (Ours Direct) & 0.738 / 0.579 & 0.583 / 0.567 & 3.94 / 7.99 & $-$0.105 & 45.1 / 45.0 & 34.0 / 30.5 & 0 \\
Qwen3.8-27B (Ours Direct) & 0.935 / 0.891 & 0.802 / 0.858 & 2.50 / 4.80 & $-$0.044 & 57.6 / 58.2 & 68.0 / 66.0 & 0 \\
Qwen2.5-VL-7B (Ours Direct) & 0.532 / 0.983 & 0.564 / 0.649 & 6.60 / 7.92 & +0.022 & 50.7 / 51.4 & 45.5 / 51.5 & 0 \\
\bottomrule
\end{tabular}
\caption{Zero-overhead Direct-mode decoding (plain scalar / interval output) for the remaining four models in Table~\ref{tab:main_train} (Qwen3.5-9B Direct appears directly in Table~\ref{tab:main_train}; Qwen2.5-VL's $0.983$ $2$\,fps Q2 $E_t$ reflects the same $k{=}0.5$ collapse artifact as Base MRoPE alongside elevated $6.60/7.92\text{s}$ MAE).}
\label{tab:direct_full}
\end{table*}

\begin{table*}[t]
\centering
\scriptsize
\setlength{\tabcolsep}{4.0pt}
\begin{tabular}{lcccccc}
\toprule
Model (Base $\to$ Ours) & Overall & Order & Direction & Speed & Attr.\ Chg. & Action \\
\midrule
Qwen3.5-9B (Full SFT) & 75.95 $\to$ 77.28 & 83.4 $\to$ 87.4 & 56.1 $\to$ 58.2 & 60.3 $\to$ 58.4 & 81.6 $\to$ 84.0 & 98.8 $\to$ 99.1 \\
GLM-4.6V-Flash (LoRA) & 73.80 $\to$ 73.23 & 77.2 $\to$ 79.8 & 53.4 $\to$ 50.1 & 59.0 $\to$ 57.1 & 83.3 $\to$ 84.0 & 96.7 $\to$ 96.2 \\
Gemma-4-26B (LoRA) & 70.25 $\to$ 71.33 & 80.5 $\to$ 82.8 & 44.8 $\to$ 48.4 & 50.5 $\to$ 48.6 & 78.5 $\to$ 79.5 & 97.9 $\to$ 98.2 \\
Qwen3.8-27B (LoRA) & 77.03 $\to$ \textbf{79.11} & 80.8 $\to$ 84.8 & 58.5 $\to$ 61.8 & 61.8 $\to$ 65.3 & 86.1 $\to$ 85.8 & 98.5 $\to$ 98.5 \\
Qwen2.5-VL-7B (Full SFT) & 71.71 $\to$ \textbf{72.97} & 75.2 $\to$ 76.5 & 50.1 $\to$ 54.0 & 54.6 $\to$ 55.8 & 80.2 $\to$ 80.2 & 98.8 $\to$ 98.5 \\
\bottomrule
\end{tabular}
\caption{Per-dimension \textsc{TempCompass} Multi-Choice breakdown ($1{,}580$ Qs) corresponding to Table~\ref{tab:cross_bench}.}
\label{tab:tc_dims}
\end{table*}

\end{document}